\pdfoutput=1
\ifdefined\pdfminorversion\pdfminorversion=7\relax\fi
\PassOptionsToPackage{table}{xcolor}
\documentclass{article}
\usepackage{iclr2027_conference,times}

\usepackage{amsmath,amsfonts,bm}

\def\eqref#1{equation~\ref{#1}}

\def\1{\bm{1}}

\def\vb{{\bm{b}}}
\def\vc{{\bm{c}}}

\def\vr{{\bm{r}}}

\def\vt{{\bm{t}}}

\DeclareMathAlphabet{\mathsfit}{\encodingdefault}{\sfdefault}{m}{sl}
\SetMathAlphabet{\mathsfit}{bold}{\encodingdefault}{\sfdefault}{bx}{n}

\usepackage{hyperref}
\hypersetup{colorlinks=true,linkcolor=black,citecolor=black,urlcolor=CodeBlue,hypertexnames=false,
  pdftitle={TACER: Verified 3D Tabletop Scene Generation for Simulation and Interaction},
  pdfauthor={Ruijie Xu, Huiwen Luo, Zhanghan Xu, Bangwei Liu, Hang Zhang, Xiongbin Wu, Xinnan Zhu, Yuzhou Ji, Tianfang Sun, Daoguo Dong, Xin Tan}}
\usepackage{url}
\usepackage{booktabs}
\usepackage{array}
\usepackage{graphicx}
\usepackage{float}
\usepackage{multirow}
\usepackage{wrapfig}

\usepackage{tikz}
\usetikzlibrary{arrows.meta,positioning,fit,backgrounds,calc,shapes.symbols}
\iclrfinalcopy
\makeatletter
\renewcommand{\@maketitle}{\begin{center}
  {\LARGE\bfseries\@title\par}\vspace{8pt}
  \@author
\end{center}}
\makeatother

\floatstyle{ruled}
\newfloat{algorithm}{tbp}{loa}
\floatname{algorithm}{Algorithm}
\newcolumntype{L}[1]{>{\raggedright\arraybackslash}p{#1}}

\definecolor{FidelityHeader}{HTML}{DCEAF7}
\definecolor{RealizationHeader}{HTML}{DDEEDB}
\definecolor{SimulationHeader}{HTML}{F6E6BF}
\definecolor{EmbodiedHeader}{HTML}{EADDEB}
\definecolor{OursGray}{HTML}{E9ECEF}
\definecolor{CodeFrame}{HTML}{8FAECC}
\definecolor{CodeBackground}{HTML}{F5F8FC}
\definecolor{CodeBlue}{HTML}{315B88}
\definecolor{CodeOrange}{HTML}{B65D2A}
\definecolor{CodeTeal}{HTML}{237A78}
\definecolor{CodeMuted}{HTML}{7A8795}

\title{TACER: Verified 3D Tabletop Scene Generation for Simulation and Interaction}

\author{%
  Ruijie Xu\textsuperscript{1}\quad Huiwen Luo\textsuperscript{2}\quad
  Zhanghan Xu\textsuperscript{3}\quad Bangwei Liu\textsuperscript{2}\quad
  Hang Zhang\textsuperscript{1}\quad Xiongbin Wu\textsuperscript{3}\\
  Xinnan Zhu\textsuperscript{1}\quad Yuzhou Ji\textsuperscript{3}\quad
  Tianfang Sun\textsuperscript{2}\quad Daoguo Dong\textsuperscript{4}\quad Xin Tan\textsuperscript{1}\\[5pt]
  {\small\textsuperscript{1}East China Normal University\quad
  \textsuperscript{2}Shanghai Artificial Intelligence Laboratory}\\
  {\small\textsuperscript{3}Shanghai Jiao Tong University\quad
  \textsuperscript{4}Fudan University}\\[6pt]
  \tikz[baseline]\node[draw=CodeFrame!75,fill=CodeBackground,rounded corners=3pt,inner xsep=10pt,inner ysep=4.5pt,align=center]{%
    {\small\textbf{Project Page:}\ \url{https://spatialagentlab.github.io/TACER/}}\\[1.5pt]
    {\footnotesize\textbf{Code \& Datasets (\textit{TACER-11K}, \textit{TabletopAudit}):}\ \textcolor{CodeMuted}{Coming soon on the project page}}%
  };}

\begin{document}

\maketitle

\begin{abstract}
Generating 3D tabletop scenes from images or text supports robot learning, but
visual and geometric plausibility alone do not establish simulation validity or
interaction usability. Existing methods largely operate on static meshes, with
limited support for functional structures. Evaluation also emphasizes static geometry
and visual judgments, offering limited evidence of dynamic validity and task
executability. To address these limitations, we present \textit{TACER}, which connects
asset construction, scene assembly, and verification-guided refinement through hierarchical
executable programs. Asset-level programs construct geometry and physical representations,
including articulation; scene-level programs organize placements and spatial relations.
Geometric checks and simulation tests guide asset or layout revisions, which are
re-executed and verified before acceptance. To independently assess scene capabilities,
we introduce \textit{TabletopAudit}, a \textbf{500}-case benchmark covering input fidelity,
3D scene quality, simulation validity, and robot task execution. TACER leads input fidelity on both input tracks.
On Embodied-100, it achieves \textbf{71.67\%} rigid-manipulation
and \textbf{60.00\%} articulated task success, compared with
\textbf{20.00\%} for TabletopGen and \textbf{5.00\%} for
TabletopGen + Articraft, respectively. To demonstrate scalability, we construct \textit{TACER-11K}: \textbf{11,399}
scenes across nine environments with physical representations, interactive assets,
and verification records. A downstream study demonstrates their utility
for demonstration collection and task-specific policy learning; on a real Franka FR3, adding TACER simulation data raises $\pi_{0.5}$ success on two tasks from 6/10 and 4/10 to 10/10 and 9/10. Together, these results
support \textit{TACER}'s effectiveness and establish \textit{TabletopAudit} as a basis
for assessing simulation readiness and interaction usability.
\end{abstract}

\section{Introduction}
\label{sec:introduction}

Generating 3D tabletop scenes from images or texts is valuable for virtual environment
creation and robot learning. Robotic applications require both simulation validity and
interaction usability: the former demands valid physical representations and plausible
dynamics, while the latter requires object functionality and spatial arrangements that
support the intended operations. Constructing scenes that meet both requirements remains a central challenge.

Recent methods advance tabletop generation through asset retrieval and layout
reasoning (MesaTask, \citealp{hao2025mesatask}), physics-aware layout correction
(STABLE, \citealp{luo2026stable}; PhyScene3D, \citealp{chen2026physcene3d}), and image-based
asset generation and simulation assembly (TabletopGen, \citealp{wang2025tabletopgen}).
However, these methods primarily operate on static meshes and their configurations,
with limited support for internal functional structures and articulated mechanisms.
Therefore, a gap remains between visually and geometrically plausible scenes
and environments that simulate reliably and support the intended interactions. Existing
evaluations provide limited evidence about this gap: principal metrics
emphasize static collisions, geometric support, and scene-level visual
judgments~\citep{hao2025mesatask,luo2026stable,chen2026physcene3d,wang2025tabletopgen}.
Although some methods report dynamic settling or robot
experiments~\citep{wang2025tabletopgen,chen2026physcene3d}, systematic verification
spanning physical validity and task execution remains limited.

Closing this gap requires establishing conditions for valid simulation and intended
interactions at both the asset and scene levels, with multiple forms of verification
guiding repair. VIGA~\citep{yin2026viga} demonstrates how a code--render--inspect
loop supports program generation and revision through visual feedback, motivating
executable code as a practical medium for construction and repair.
We introduce \textit{TACER}, which connects asset construction, scene assembly, and
verification-guided repair through a hierarchical executable program.
Asset-level programs make objects physically and functionally executable, while scene-level programs organize them into layouts that preserve support, clearance, and interaction access.
Relation checks
and simulation tests assess contact, stability, and articulation clearance, with shared
object identities linking failures to construction operations. The system revises
assets or layouts, replays affected steps, and renews downstream checks, accepting revisions
only when verification improves without regressions.

To better assess simulation validity and interaction usability, we introduce
\textit{TabletopAudit}, an independent benchmark extending scene evaluation to dynamic
simulation and robot task execution. It measures input fidelity and 3D scene quality on
\textbf{500} cases with paired Text and Image tracks, and simulation validity and task
execution on Embodied-100. TACER leads input fidelity on both tracks and all reported image-track metrics against the main baselines. Under a shared execution protocol, it achieves
\textbf{71.67\%} rigid-manipulation task success versus
\textbf{20.00\%} for TabletopGen, and \textbf{60.00\%} articulated
task success versus \textbf{5.00\%} for TabletopGen augmented with
Articraft-generated assets. Ablations assess the
contributions of the program representation, asset routing, verification, and refinement.

To assess scalability, we build \textit{TACER-11K}, a dataset of \textbf{11,399} tabletop scenes across nine environments. Built for physical simulation, it includes physical representations, interactive assets, and verification records, providing diverse environments for robot evaluation and interaction data collection. To assess utility, we conduct a downstream screwdriver-to-tray study, showing that generated workbench scenes support demonstration collection and task-specific policy learning. On a real Franka FR3, policies co-trained with data from TACER twins of real workspaces solve 10/10 and 9/10 test layouts on two tasks. Project page: \url{https://spatialagentlab.github.io/TACER/} (code, TabletopAudit, and TACER-11K will be released soon).

Our contributions are threefold:
\begin{itemize}
    \item We introduce \textit{TACER}, which connects asset construction and scene assembly through hierarchical executable programs, using verification of physical and interaction requirements to guide asset and layout repair for tabletop simulation and robotic interaction.
    \item We establish \textit{TabletopAudit}, extending tabletop generation evaluation from input fidelity and static scene quality to dynamic simulation and robot task execution, providing an independent, layered assessment of simulation readiness and interaction usability.
    \item We construct \textit{TACER-11K}, comprising \textbf{11,399} tabletop scenes across nine environments built for physical simulation, demonstrating the framework's scalability and validating the utility of generated scenes for demonstration collection and task-specific policy learning, including transfer to a real robot.
\end{itemize}

\section{Related Work}
\label{sec:related_work}

\noindent\textbf{Tabletop Scene Generation}\enspace
MesaTask~\citep{hao2025mesatask} generates tabletop layouts through
task-relevant object and relation reasoning.
STABLE~\citep{luo2026stable} and PhyScene3D~\citep{chen2026physcene3d}
introduce physics-aware layout correction, while
TabletopGen~\citep{wang2025tabletopgen} combines image-based asset
generation with interactive simulation.
These methods primarily adjust the spatial configurations of object
meshes, with limited support for constructing internal functional
structures and articulated mechanisms or correcting asset-level
physical defects. These limitations constrain the usability of
generated scenes for the intended robot interactions, since layout
correction alone cannot resolve missing or unsuitable asset structures.
\textit{TACER} incorporates both asset construction and scene assembly
into verification and repair, while \textit{TabletopAudit} separately
assesses scene quality, simulation validity, and robot task execution.

\medskip
\noindent\textbf{Code-Native and Agentic 3D Scene Construction}\enspace
LayoutGPT~\citep{feng2023layoutgpt}, Holodeck~\citep{yang2024holodeck}, and
LayoutVLM~\citep{sun2025layoutvlm} generate and refine structured layouts.
I-Design~\citep{celen2024idesign}, LLPlace~\citep{yang2024llplace},
OptiScene~\citep{yang2025optiscene}, and InstructScene~\citep{lin2024instructscene}
support personalized design, editing, preferences, or semantic-graph priors.
Chat2Layout~\citep{wang2024chat2layout},
AnyHome~\citep{fu2024anyhome}, and Imaginarium~\citep{zhu2025imaginarium}
support conversational, open-vocabulary, or vision-guided construction.
SceneWeaver~\citep{yang2025sceneweaver}, SceneSmith~\citep{scenesmith2026},
and SAGE~\citep{xia2026sage} use tools, self-reflection, or simulator feedback.
Code-as-Room~\citep{yang2026codeasroom} uses staged executable Blender programs.
SceneCode~\citep{wang2026scenecode} represents editable articulated scenes
with executable programs, asset routing, and a persistent state registry.
Joint verification of asset structures and spatial conditions for tabletop
interaction remains limited. \textit{TACER} links physical and interaction checks
to asset- and scene-level programs, using failures to guide repair and
re-execution with renewed downstream verification.

\section{Method}
\label{sec:method}

\subsection{Problem Formulation and Overview}
\label{sec:method_overview}

TACER formulates tabletop scene generation as a simulator-in-the-loop construction
problem. Given an image or text description $x$, it uses the provided or
text-generated image as reference. A verified run returns an executable program
$P^\star$, the 3D scene $S^\star$, and verification evidence $E^\star$:
\begin{equation}
    (P^\star,S^\star,E^\star)=\operatorname{TACER}(x),
    \qquad
    S^\star=\operatorname{Execute}(P^\star),
    \qquad
    \operatorname{Verify}(P^\star,S^\star,E^\star)=1.
\end{equation}
The superscript $\star$ denotes results that satisfy all required verification
criteria. We define $P=(P^a,P^s)$, where
$P^a=\{p_i^{\mathrm{asset}}\}_{o_i\in O}$ is the set of asset-level programs,
$p_i^{\mathrm{asset}}$ specifies the construction of object $o_i$, and $P^s$
assembles the assets into a scene.



\begin{figure*}[t]
    \centering
    \includegraphics[width=\textwidth]{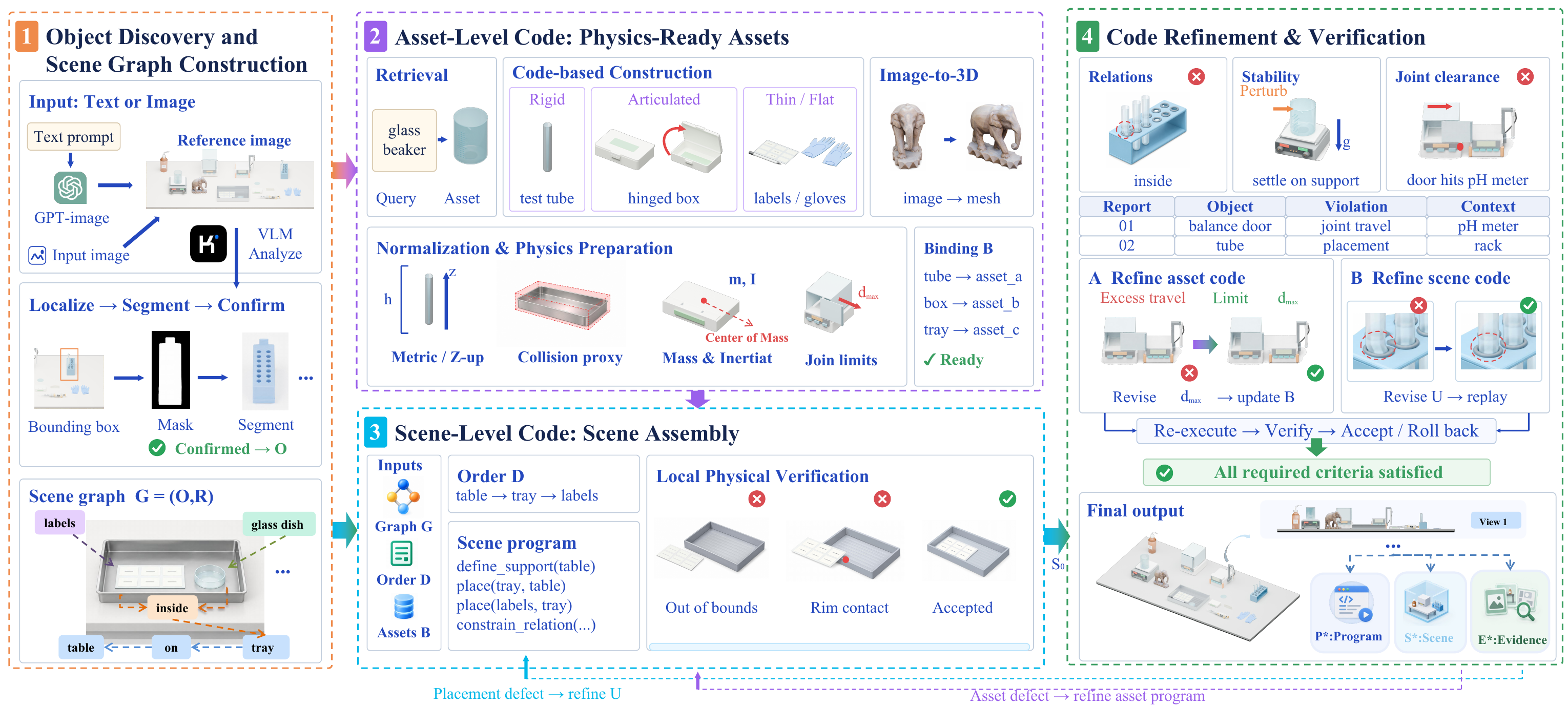}
    \vspace{-6pt}
    \caption{\textbf{TACER overview.} (1) Discover objects and relations; derive construction dependencies. (2) Build physics-ready assets. (3) Assemble assets with scene-level code in dependency order and check placements. (4) Verify relations, stability, and motion clearance; repair and replay the responsible code. Export the program, scene, and evidence only if all required checks pass.}
    \label{fig:tacer_pipeline}
    \vspace{-6pt}
\end{figure*}

A controller coordinates multi-stage generation, while a verifier evaluates
intermediate outputs to guide acceptance, refinement, or rollback. As shown in
Figure~\ref{fig:tacer_pipeline}, TACER identifies objects and relations from the
reference image, constructs physics-ready assets, and assembles them with
scene-level code. Verification requires valid physical representations for all
required objects, the intended spatial, support, and containment relations to hold, and the
scene to remain physically stable; articulated objects additionally require valid
joints and sufficient motion clearance. Failures are traced to the responsible
asset or placement instruction, whose code is revised and re-executed. TACER
exports the program, scene, and evidence only when all criteria are satisfied,
i.e., $\operatorname{Verify}=1$.

\subsection{Object Discovery and Scene Graph Construction}
\label{sec:method_scene_graph}

An off-the-shelf vision-language model (VLM) proposes open-vocabulary objects
from the reference image. After confirmation, TACER forms the object set $O$
and infers relations $R$, obtaining the scene graph $G=(O,R)$ and dependency graph
$D=\operatorname{Dep}(R)$. Relations in $R$ describe support, containment, and
relative position; $D$ derives from support and containment so that supporting
objects precede their dependents during assembly.

Each object is assigned a stable identifier. The VLM predicts its semantic
category, articulation properties, likely supporting object, and coarse image
region, then localizes it with a bounding box. For small objects, the VLM
performs localization within a crop defined by the supporting object's bounding
box and the predicted coarse region. TACER uses the localized boxes to guide
segmentation with SAM 3~\citep{carion2025sam3segmentconcepts} and associates the
resulting masks with their objects. Candidates satisfying the confirmation
criteria are marked as \texttt{confirmed} and included in $O$; unresolved
candidates remain \texttt{pending} and are excluded from construction.
Appendix~\ref{app:object_confirmation} provides details on object confirmation,
relation inference, and dependency construction.

\subsection{Asset-Level Code: Constructing Physics-Ready Assets}
\label{sec:method_assets}

TACER uses three routes: asset retrieval, code-based
construction, and image-to-3D generation. For each confirmed object $o_i\in O$,
routing rules filter unsuitable routes, and the VLM ranks the rest. TACER
attempts them in order until one succeeds, recording each route, outcome, and
failure reason. The selected asset program $p_i^{\mathrm{asset}}$ uses object
cues to generate a 3D asset:
\begin{equation}
    a_i=\operatorname{ExecuteAsset}(p_i^{\mathrm{asset}}), \qquad
    b_i=\operatorname{Bind}(o_i,a_i), \qquad
    B=\{b_i\}_{o_i\in O}.
\end{equation}
Here, $b_i$ binds object $o_i$ to asset $a_i$ and records its source and
construction parameters. The bindings $B$ are passed to the scene-level program
${P^s}$; assets are constructed independently without assigning their final scene
poses.

Asset retrieval selects matching 3D assets from a preprocessed
MesaTask-10K~\citep{hao2025mesatask} collection, indexed by category, textual
description, material, and dimensions. Code-based construction has three
branches: rigid, articulated (e.g., hinged), and thin/flat. Rigid programs
assemble fixed components, including internal structures such as tray dividers.
Articulated programs use Articraft~\citep{zhou2026articraft} to generate Python
programs specifying part geometry and joints, which are compiled into GLB and
URDF representations. Thin/flat programs construct shallow meshes and extract
surface textures from the reference image. Image-to-3D generation uses
TRELLIS~\citep{xiang2025trellis} to generate textured assets from segmented
object images when the geometry or appearance is difficult to reproduce
procedurally.

Before assembly, assets use a metric $Z$-up coordinate system, canonical orientation,
render geometry, collision geometry preserving required functional structures,
and physical properties; articulated assets
additionally require a valid URDF with joint definitions and motion limits. An
asset is accepted only if its geometry, canonical pose, and required simulation
representations are valid, i.e., $\operatorname{VerifyAsset}(b_i)=1$ for every
$o_i\in O$. Placeholder geometry is rejected regardless of object size.
Appendix~\ref{app:asset_preparation} details routing, physical preparation, and budgets.

\subsection{Scene-Level Code: Assembling Assets into a Scene}
\label{sec:method_scene_code}

Given the scene graph $G$, dependency graph $D$, and asset bindings $B$, TACER
generates and executes the scene-level program
$P^s=\operatorname{GenerateSceneCode}(G,D,B)$ to obtain
$S_0=\operatorname{ExecuteScene}(P^s)$. The program contains three instruction
types: \texttt{define\_support} specifies a root support and its surface;
\texttt{place} binds an object to its asset and specifies its supporting object,
target position, and orientation; and \texttt{constrain\_relation} encodes $R$ as
layout constraints. TACER executes these instructions in $D$ order, allowing the
controller to revise and re-execute the responsible instruction when verification
fails.

TACER initializes object positions from image-space bounding boxes. For object
$o_i$ and its supporting object $s$, let
$(c_i^x,c_i^y)$ and $(c_s^x,c_s^y)$ denote their bounding-box centers,
and let $w_s,h_s$ denote the support-box width and height in pixels. The initial
position is
\begin{equation}
    x_i=\frac{c_i^x-c_s^x}{w_s}W_s,
    \qquad
    y_i=\frac{c_i^y-c_s^y}{h_s}D_s,
    \qquad
    z_i=z_s^{\mathrm{top}}+\frac{H_i}{2}.
    \label{eq:placement_init}
\end{equation}
where $W_s,D_s$ are the physical width and depth of the supporting object,
$z_s^{\mathrm{top}}$ is its surface height, and $H_i$ is the object's vertical
bounding-box extent. The normalized image offsets provide approximate physical
offsets from the support center, while $z_i$ places the object on its surface;
this is an initialization rather than perspective reconstruction. TACER uses the
asset's canonical orientation by default and stores available rotation estimates
in the corresponding \texttt{place} instruction. If bounding boxes are
unavailable, relations in $R$ define an initial placement region, while unresolved
relations remain explicit constraints in $P^s$.

During execution, out-of-bounds targets are moved into the valid support region.
If a target pose intersects an already placed object, TACER searches nearby
positions in increasing distance from the initial target. Candidate placements
are locally checked using the asset representations in
Section~\ref{sec:method_assets} and the verification criteria in
Section~\ref{sec:method_harness}. After all required objects are placed,
execution returns $S_0$, object poses, and a record for verification and refinement.

\subsection{Simulation-Guided Code Refinement and Verification}
\label{sec:method_harness}
\label{sec:method_export}


TACER checks spatial relations, physical stability under settling and perturbations,
and articulation clearance, linking violations and affected objects through their
identifiers to asset bindings $B$ and scene-level program $P^s$. Based on this evidence,
the controller localizes each failure to the asset or scene level: asset-level
failures trigger refinement of $p_i^{\mathrm{asset}}$ or replacement of the
asset and binding $b_i$, while scene-level failures are addressed by
revising placement instructions in $P^s$ (Figure~\ref{fig:tacer_pipeline}).

Consider two objects that each pass the asset checks but overlap when placed
together. The failure identifies a pair of poses in the assembled scene. TACER
keeps both geometries and edits the placement instruction for one object. A
move that separates the pair can still violate a requested spatial relation or
leave the moved object unstable on its support. TACER therefore replays the
placement and checks both the original relations and scene stability before
accepting the edit. This type of overlap occurred 101 times in the 500
Image-track runs (Appendix~\ref{app:repair_acceptance}).

Each refined program is re-executed according to $D$ and re-verified. A candidate
is accepted only if verification improves without regressions; otherwise, TACER
restores the last accepted program. Revisiting an earlier stage invalidates and
recomputes downstream checks. Within a fixed budget, this process continues until
the required criteria are satisfied. TACER then re-executes the accepted program
and performs final scene-level verification before returning
$(P^\star,S^\star,E^\star)$; violations remaining at budget exhaustion leave the
scene unverified. Appendices~\ref{app:stage_gates}--\ref{app:repair_acceptance}
specify verification thresholds, articulation sampling, and acceptance rules;
Algorithm~\ref{alg:tacer_repair_replay} formalizes refinement and final verification.

\subsection{TACER-11K Dataset}
\label{sec:method_dataset}

\begin{figure}[t]
    \centering
    \includegraphics[width=\linewidth]{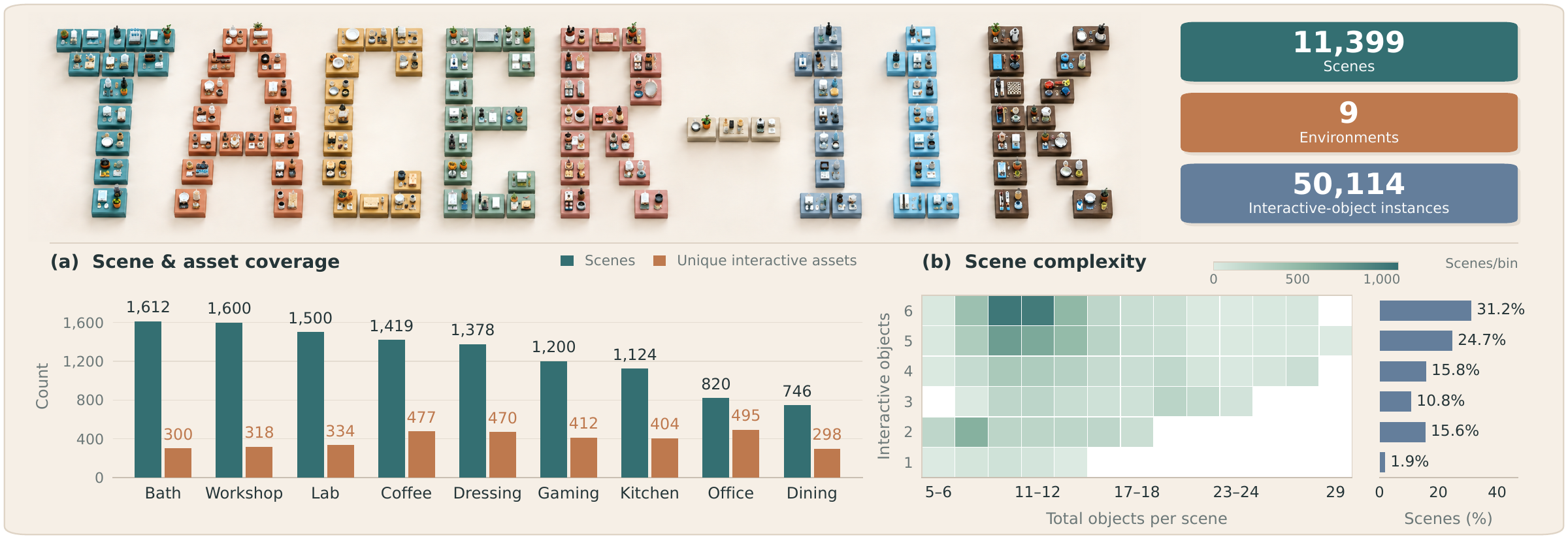}
    \vspace{-6pt}
    \caption{\textbf{TACER-11K composition.} Top: dataset name and totals.
    (a) Scenes and distinct interactive assets by environment; assets may be shared.
    (b) Scene counts by interactive and total objects (two-object bins; final bin: 29).
    White indicates zero; right bars show percentages.}
    \label{fig:tacer11k_statistics}
    \vspace{-4pt}
\end{figure}

To assess scalability, we construct TACER-11K with 11,399 tabletop scenes
across nine tabletop environments, including office desks, laboratory benches,
and workshop tables, and 50,114 interactive-object instances. Scenes contain
5--29 objects, averaging 12.50 objects and 4.40 interactive objects. Physical asset
representations, interactive objects, and available simulation evidence support
robot evaluation and interaction data collection. Programs $P^a$ and $P^s$,
asset bindings $B$, dependencies $D$, and asset sources are retained for inspection
and further refinement.
Figure~\ref{fig:tacer11k_statistics} summarizes the statistics;
Appendix~\ref{app:tacer11k} provides detailed definitions. TACER-11K, TabletopAudit,
and the codebase will be released soon on the project page.

\section{TabletopAudit: Evaluating Simulation Readiness and Interaction Usability}
\label{sec:benchmark}
\label{sec:benchmark_reporting}

Existing tabletop evaluations emphasize visual judgments and static geometric
measures~\citep{hao2025mesatask,wang2025tabletopgen}, providing limited evidence of
simulation readiness and interaction usability. Building on the requirement-driven
perspective of SceneEval~\citep{tam2026sceneeval}, we introduce
\textbf{TabletopAudit}, an independent benchmark spanning input fidelity, 3D scene
quality, simulation validity, and robot task execution.

TabletopAudit contains 500 cases across nine tabletop domains: 333 from six
indoor domains in MesaTask~\citep{hao2025mesatask} and 167 newly constructed
laboratory, office, and workshop cases. Each case pairs a text specification
with a reference image; the 167 new cases use GPT-image-2. All pairs are manually
verified, with evaluation requirements retained (Appendix~\ref{app:benchmark_composition}).
The Text track uses the full specification; the Image track uses only the reference image.

\begin{figure}[htbp]
    \centering
    \includegraphics[width=\linewidth]{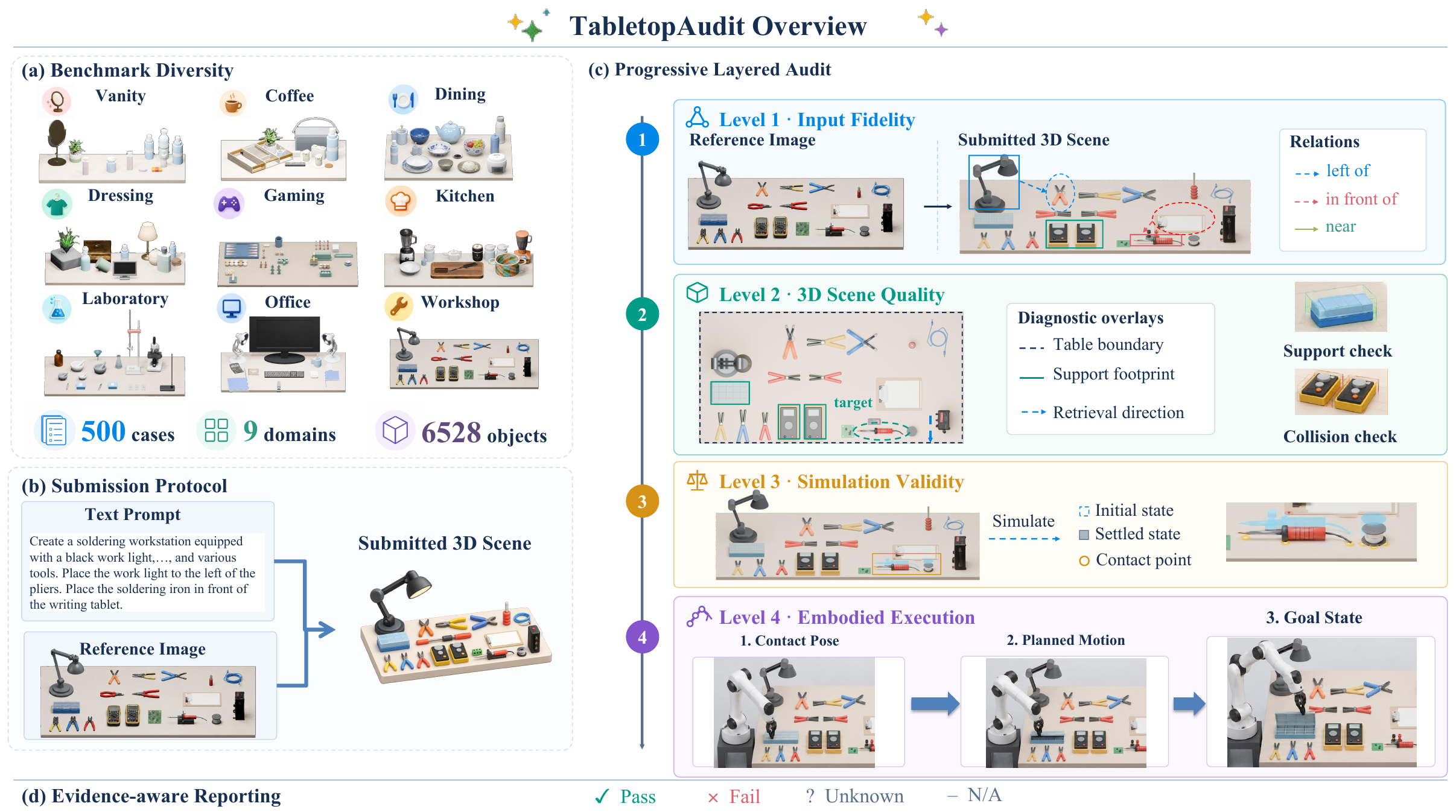}
    \vspace{-6pt}
    \caption{\textbf{TabletopAudit overview.} (a) Nine domains. (b) Shared
    Text/Image submissions. (c) Four audit levels. (d) Evidence-aware outcomes.}
    \label{fig:benchmark_overview}
    \vspace{-4pt}
\end{figure}

Input Fidelity and 3D Scene Quality are evaluated on all 500 cases. For Simulation
Validity and Embodied Execution, we select 100 cases across all nine domains as
\textbf{Embodied-100}: \textbf{RigidManip-60} for rigid-object tasks and
\textbf{Articulation-40} for articulated-object tasks. Each case specifies a
robot task and the annotations required for execution and success evaluation,
and all scene--task pairs are manually reviewed. Appendix~\ref{app:embodied100}
details the annotations and execution protocol; Figure~\ref{fig:benchmark_overview}
summarizes the benchmark.

\textbf{Input Fidelity} covers count (\texttt{CNT}), relation (\texttt{REL}),
placement (\texttt{PLC}), and attribute (\texttt{ATR}) requirements.
\textbf{3D Scene Quality} measures collision (\texttt{COL}), support (\texttt{SUP}),
and, on the Text track, workspace boundary (\texttt{EDGE}) and access clearance
(\texttt{CLR}); the Image track additionally reports LPIPS~\citep{zhang2018lpips},
DINOv2~\citep{oquab2024dinov2}, and CLIP~\citep{radford2021clip}.
\textbf{Simulation Validity} covers loading (\texttt{LOAD}), physics advancement
(\texttt{PHYS}), and target settling (\texttt{STAB}). \textbf{Embodied Execution} covers
grasp or interaction-pose generation (\texttt{GRASP}/\texttt{POSE}), reachability
(\texttt{REACH}), planning (\texttt{PLAN}), physical execution
(\texttt{PICK}/\texttt{MOVE}), and task completion (\texttt{TASK}).

Methods submit final scenes through a common interface. Evaluation uses frozen
requirements and shared simulation and robot protocols, independently of each
method's construction process. Outcomes
are \texttt{pass}, \texttt{fail}, or \texttt{unknown}, with \texttt{N/A} reserved
for inapplicable units;
results are reported separately by track and level.
Appendices~\ref{app:metric_definitions}--\ref{app:evaluation_settings} specify metrics,
aggregation, and submission requirements; Appendix~\ref{app:embodied100} gives execution protocols.

\begingroup
\setlength{\intextsep}{6pt plus 1pt minus 1pt}
\setlength{\textfloatsep}{8pt plus 1pt minus 1pt}
\setlength{\floatsep}{6pt plus 1pt minus 1pt}
\section{Experiments}
\label{sec:experiments}

We assess input fidelity and construction quality
(\S\ref{sec:exp_text}--\ref{sec:exp_image}), simulation readiness and interaction
usability (\S\ref{sec:exp_embodied}), and component contributions
(\S\ref{sec:exp_ablation}). We then use generated scenes to train manipulation
policies in simulation (\S\ref{sec:exp_policy}) and evaluate transfer to a
physical robot (\S\ref{sec:exp_real_robot}).

\paragraph{Setup.}
We follow TabletopAudit (Section~\ref{sec:benchmark}) on the 500-case Text and
Image tracks and use Embodied-100 for simulation validity and embodied execution.
Text-track baselines are Holodeck-table, adapted from
Holodeck~\citep{yang2024holodeck}, MesaTask~\citep{hao2025mesatask}, and
TabletopGen~\citep{wang2025tabletopgen}; Image-track baselines are
MIDI~\citep{huang2025midi}, SAM3D~\citep{sam3dteam2025sam3d3dfyimages}, and TabletopGen. On Embodied-100, we compare against TabletopGen, adding an
Articraft~\citep{zhou2026articraft} route for articulated assets. For simulation and embodied
evaluation, all methods use the same robot, pose generators,
cuRobo~\citep{sundaralingam2023curobo} configuration, Isaac
Sim~\citep{nvidia2026isaacsim} settings, and evaluation budgets
(Appendix~\ref{app:embodied100}). TACER synthesizes
intermediate reference images for text inputs with GPT-image-2 and uses Kimi-K3
for all VLM components. On the Text track, TabletopGen uses Seedream~5 reference images, Kimi-K3, and TRELLIS. On the Image track, it uses the benchmark images, enables object redrawing and occlusion repair, and generates auxiliary overhead views with GPT-image-2. MIDI receives up to seven instances with annotation-assisted masks; SAM3D receives instance masks and categories derived from benchmark annotations. Appendix~\ref{app:new_baselines} further compares SceneSmith and GPT-6 Astra on a 50-case subset.

\subsection{Text-conditioned Construction}
\label{sec:exp_text}

Table~\ref{tab:text_results} shows TACER leads overall input
fidelity. Holodeck-table scores well on \texttt{COL} and \texttt{EDGE} but poorly
on \texttt{CNT} and \texttt{REL}, and MesaTask remains weak in input fidelity and
collision avoidance. TabletopGen improves \texttt{CNT} and leads \texttt{SUP}, but
reaches only 24.20\% \texttt{REL} and 26.14\% \texttt{PLC}; TACER raises these to
78.65\% and 95.82\% while leading \texttt{COL} and \texttt{CLR}.
TACER better preserves objects, relations, and access clearance
(Figure~\ref{fig:text_comparison}); Figure~\ref{fig:text_comparison_previous} provides further comparisons.

\begin{figure}[htbp]
    \centering
    \includegraphics[width=\linewidth,trim=0 17bp 0 13bp,clip]{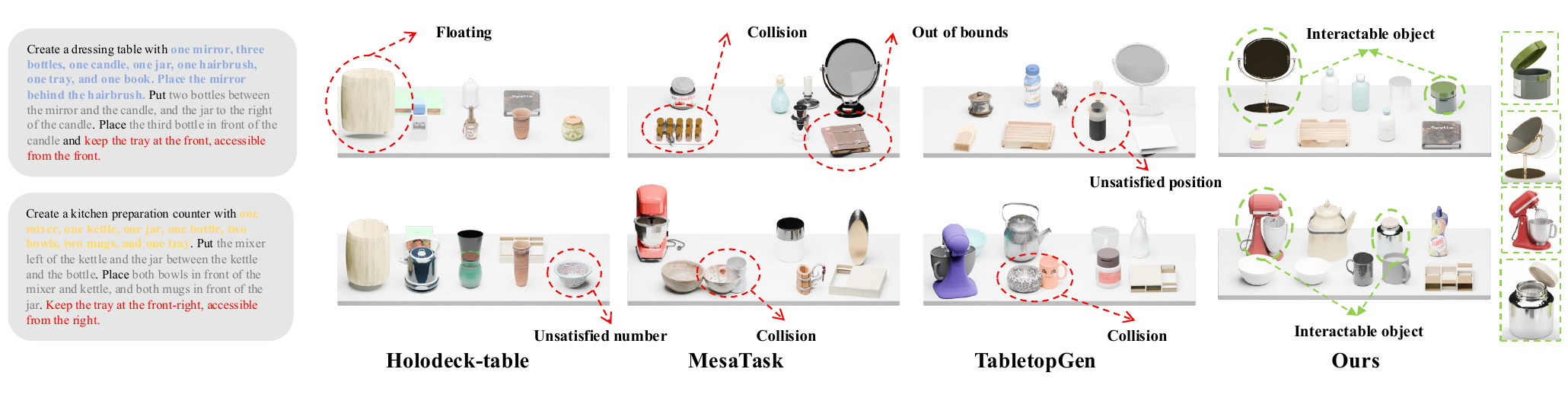}
    \vspace{-6pt}
    \caption{\textbf{Text-conditioned results.} Red callouts mark baseline failures.}
    \label{fig:text_comparison}
    \vspace{-4pt}
\end{figure}

\begin{table}[H]
\centering
\caption{\textbf{Text-conditioned results on TabletopAudit.}
Pass rates (\%); best in bold.}
\label{tab:text_results}
\resizebox{\linewidth}{!}{%
\begin{tabular}{lcccccccc}
\toprule
\multirow{2}{*}{Method}
& \multicolumn{4}{c}{\cellcolor{FidelityHeader}\textbf{Input Fidelity}}
& \multicolumn{4}{c}{\cellcolor{RealizationHeader}\textbf{3D Scene Quality}} \\
\cmidrule(lr){2-5}\cmidrule(lr){6-9}
& \cellcolor{FidelityHeader}CNT $\uparrow$
& \cellcolor{FidelityHeader}REL $\uparrow$
& \cellcolor{FidelityHeader}PLC $\uparrow$
& \cellcolor{FidelityHeader}ATR $\uparrow$
& \cellcolor{RealizationHeader}COL $\uparrow$
& \cellcolor{RealizationHeader}SUP $\uparrow$
& \cellcolor{RealizationHeader}EDGE $\uparrow$
& \cellcolor{RealizationHeader}CLR $\uparrow$ \\
\midrule
Holodeck-table & 18.43 & 7.20 & 17.98 & 19.76 & 97.20 & 94.87 & \textbf{98.71} & 58.40 \\
MesaTask       & 23.83 & 9.80 & 21.95 & 22.86 & 9.40 & 83.99 & 97.49 & 10.00 \\
TabletopGen    & 67.80 & 24.20 & 26.14 & 56.68 & 67.60 & \textbf{99.05} & 96.54 & 63.60 \\
\rowcolor{OursGray}
Ours           & \textbf{99.86} & \textbf{78.65} & \textbf{95.82} & \textbf{68.35} & \textbf{99.40} & 98.65 & 98.61 & \textbf{75.80} \\
\bottomrule
\end{tabular}}
\end{table}

\subsection{Image-conditioned Construction}
\label{sec:exp_image}

Table~\ref{tab:image_results} shows that TACER leads all reported image-track
metrics among these baselines; GPT-6 Astra attains slightly higher DINOv2 similarity but much lower input fidelity and task success (Appendix~\ref{app:new_baselines}). Relative to SAM3D, \texttt{REL}/\texttt{PLC} increase from
63.25/53.25\% to 82.36/97.88\%, with the highest \texttt{COL} and \texttt{SUP}.
Relative to TabletopGen, LPIPS decreases from 0.3896 to 0.2589 and DINOv2
similarity increases from 0.6463 to 0.8466. Figure~\ref{fig:image_comparison}
shows better preservation of small objects, local arrangements, and scene layout,
including a real laboratory reconstruction; Figure~\ref{fig:image_comparison_previous}
provides additional examples.

\begin{figure}[!ht]
    \centering
    \includegraphics[width=0.9\linewidth]{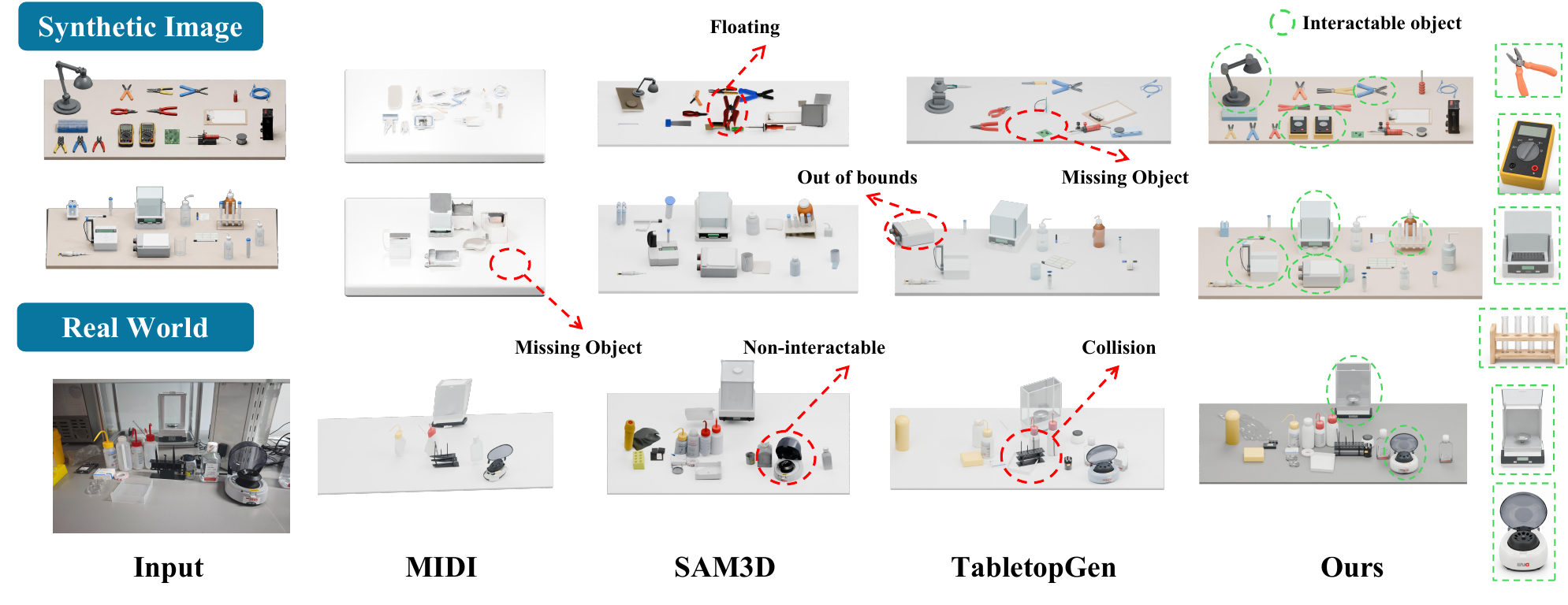}
    \vspace{-6pt}
    \caption{\textbf{Image-conditioned results.} Synthetic and real-image
    comparisons; red marks failures.}
    \label{fig:image_comparison}
    \vspace{-4pt}
\end{figure}

\begin{table}[!htbp]
\centering
\caption{\textbf{Image-track results.} Pass rates and appearance metrics; bold
marks best. MIDI and SAM3D use annotation-assisted masks; SAM3D also uses benchmark instance categories.}
\label{tab:image_results}
\resizebox{\linewidth}{!}{%
\begin{tabular}{lccccccccc}
\toprule
\multirow{2}{*}{Method}
& \multicolumn{4}{c}{\cellcolor{FidelityHeader}\textbf{Input Fidelity}}
& \multicolumn{5}{c}{\cellcolor{RealizationHeader}\textbf{3D Scene Quality}} \\
\cmidrule(lr){2-5}\cmidrule(lr){6-10}
& \cellcolor{FidelityHeader}CNT $\uparrow$
& \cellcolor{FidelityHeader}REL $\uparrow$
& \cellcolor{FidelityHeader}PLC $\uparrow$
& \cellcolor{FidelityHeader}ATR $\uparrow$
& \cellcolor{RealizationHeader}COL $\uparrow$
& \cellcolor{RealizationHeader}SUP $\uparrow$
& \cellcolor{RealizationHeader}IMG-LPIPS $\downarrow$
& \cellcolor{RealizationHeader}IMG-DINO $\uparrow$
& \cellcolor{RealizationHeader}IMG-CLIP $\uparrow$ \\
\midrule
MIDI        & 49.29 & 20.55 & 12.05 & 28.68 & 44.80 & 19.29 & 0.4126 & 0.6542 & 0.8741 \\
SAM3D       & 98.95 & 63.25 & 53.25 & 60.13 & 81.20 & 99.35 & 0.3594 & 0.6063 & 0.7684 \\
TabletopGen & 76.42 & 31.60 & 34.94 & 61.83 & 74.80 & 99.23 & 0.3896 & 0.6463 & 0.8982 \\
\rowcolor{OursGray}
Ours        & \textbf{99.67} & \textbf{82.36} & \textbf{97.88} & \textbf{84.62} & \textbf{98.80} & \textbf{99.55} & \textbf{0.2589} & \textbf{0.8466} & \textbf{0.9199} \\
\bottomrule
\end{tabular}}
\end{table}

\begin{samepage}
\subsection{Simulation Validity and Embodied Execution}
\label{sec:exp_embodied}
Table~\ref{tab:sim_embodied_results} evaluates simulation validity and embodied
execution on Embodied-100. On RigidManip-60, TACER improves
\texttt{STAB}/\texttt{PLAN}/\texttt{TASK} from 56.67/33.33/20.00\% to
93.33/85.00/71.67\%. On Articulation-40, TACER achieves 85.00\% \texttt{STAB}
and 60.00\% \texttt{TASK}, compared with 32.50\% \texttt{STAB} and 5.00\%
\texttt{TASK} for TabletopGen augmented with Articraft. The gaps between settling,
planning, and completion show that simulation validity alone does not establish
interaction usability. Figure~\ref{fig:embodied_execution_examples}
contrasts successful placement and lid opening in TACER scenes with failed
baseline attempts. Appendix~\ref{app:interaction_sequences} provides further interaction examples.
\par
\end{samepage}

\begin{table}[H]
\centering
\caption{\textbf{Embodied-100 results.}
Cumulative pass rates (\%).}
\label{tab:sim_embodied_results}
\resizebox{\linewidth}{!}{%
\begin{tabular}{lcccccccc}
\toprule
\multicolumn{9}{c}{\textit{(a) RigidManip-60}} \\
\midrule
\multirow{2}{*}{Method}
& \multicolumn{3}{c}{\cellcolor{SimulationHeader}\textbf{Simulation Validity}}
& \multicolumn{5}{c}{\cellcolor{EmbodiedHeader}\textbf{Embodied Execution}} \\
\cmidrule(lr){2-4}\cmidrule(lr){5-9}
& \cellcolor{SimulationHeader}LOAD $\uparrow$
& \cellcolor{SimulationHeader}PHYS $\uparrow$
& \cellcolor{SimulationHeader}STAB $\uparrow$
& \cellcolor{EmbodiedHeader}GRASP $\uparrow$
& \cellcolor{EmbodiedHeader}REACH $\uparrow$
& \cellcolor{EmbodiedHeader}PLAN $\uparrow$
& \cellcolor{EmbodiedHeader}PICK $\uparrow$
& \cellcolor{EmbodiedHeader}TASK $\uparrow$ \\
\midrule
TabletopGen & 81.67 & 63.33 & 56.67 & 46.67 & 40.00 & 33.33 & 23.33 & 20.00 \\
\rowcolor{OursGray}
Ours        & \textbf{100.00} & \textbf{96.67} & \textbf{93.33} & \textbf{90.00} & \textbf{86.67} & \textbf{85.00} & \textbf{78.33} & \textbf{71.67} \\
\bottomrule
\end{tabular}}

\vspace{0.3em}

\resizebox{\linewidth}{!}{%
\begin{tabular}{lcccccccc}
\toprule
\multicolumn{9}{c}{\textit{(b) Articulation-40}} \\
\midrule
\multirow{2}{*}{Method}
& \multicolumn{3}{c}{\cellcolor{SimulationHeader}\textbf{Simulation Validity}}
& \multicolumn{5}{c}{\cellcolor{EmbodiedHeader}\textbf{Embodied Execution}} \\
\cmidrule(lr){2-4}\cmidrule(lr){5-9}
& \cellcolor{SimulationHeader}LOAD $\uparrow$
& \cellcolor{SimulationHeader}PHYS $\uparrow$
& \cellcolor{SimulationHeader}STAB $\uparrow$
& \cellcolor{EmbodiedHeader}POSE $\uparrow$
& \cellcolor{EmbodiedHeader}REACH $\uparrow$
& \cellcolor{EmbodiedHeader}PLAN $\uparrow$
& \cellcolor{EmbodiedHeader}MOVE $\uparrow$
& \cellcolor{EmbodiedHeader}TASK $\uparrow$ \\
\midrule
TabletopGen + Articraft & 87.50 & 67.50 & 32.50 & 25.00 & 20.00 & 10.00 & 5.00 & 5.00 \\
\rowcolor{OursGray}
Ours        & \textbf{100.00} & \textbf{95.00} & \textbf{85.00} & \textbf{77.50} & \textbf{72.50} & \textbf{70.00} & \textbf{62.50} & \textbf{60.00} \\
\bottomrule
\end{tabular}}
\end{table}

\begin{figure}[H]
    \centering
    \includegraphics[width=0.85\linewidth]{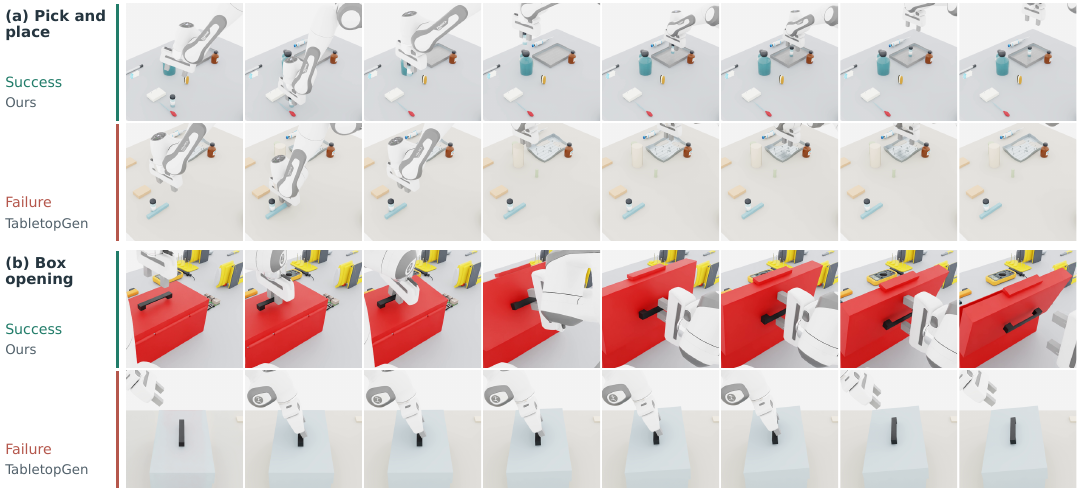}
    \vspace{-6pt}
    \caption{\textbf{Embodied execution.} (a) Pick and place. (b) Box opening.
    Top: TACER successes; bottom: baseline failures. Frames progress from left to right.}
    \label{fig:embodied_execution_examples}
    \vspace{-4pt}
\end{figure}

\subsection{Ablation Studies}
\label{sec:exp_ablation}

Table~\ref{tab:ablation} compares variants (Appendix~\ref{app:ablation_configurations})
under matched conditions.
Removing the hierarchical program lowers \texttt{REL}/\texttt{PLC} by
14.13/11.75 points. Single-route construction lowers articulated \texttt{TASK}
from 60.00\% to 10.00\%. Without staged verification or local refinement, rigid
\texttt{STAB} falls from 93.33\% to 68.33\% or 51.67\%, and \texttt{TASK} from
71.67\% to 30.00\% or 23.33\%, respectively.

\begin{table}[H]
\centering
\caption{\textbf{Ablations.} Pass rates (\%) except IMG-DINO; bold marks best.}
\label{tab:ablation}
\setlength{\tabcolsep}{3pt}
\renewcommand{\arraystretch}{1.05}
\resizebox{\linewidth}{!}{%
\begin{tabular}{l*{12}{c}}
\toprule
\textbf{Method}
& \multicolumn{4}{c}{\cellcolor{FidelityHeader}\textbf{Input Fidelity}}
& \multicolumn{3}{c}{\cellcolor{RealizationHeader}\textbf{3D Scene Quality}}
& \multicolumn{3}{c}{\cellcolor{SimulationHeader}\textbf{Simulation Validity}}
& \multicolumn{2}{c}{\cellcolor{EmbodiedHeader}\textbf{Embodied Execution}} \\
\cmidrule(lr){2-5}\cmidrule(lr){6-8}\cmidrule(lr){9-11}\cmidrule(lr){12-13}
& \multicolumn{4}{c}{\cellcolor{FidelityHeader}Image track}
& \multicolumn{3}{c}{\cellcolor{RealizationHeader}Image track}
& \multicolumn{2}{c}{\cellcolor{SimulationHeader}RigidManip-60}
& \cellcolor{SimulationHeader}Articulation-40
& \cellcolor{EmbodiedHeader}RigidManip-60
& \cellcolor{EmbodiedHeader}Articulation-40 \\
\cmidrule(lr){9-10}\cmidrule(lr){11-11}\cmidrule(lr){12-12}\cmidrule(lr){13-13}
& \cellcolor{FidelityHeader}CNT $\uparrow$
& \cellcolor{FidelityHeader}REL $\uparrow$
& \cellcolor{FidelityHeader}PLC $\uparrow$
& \cellcolor{FidelityHeader}ATR $\uparrow$
& \cellcolor{RealizationHeader}COL $\uparrow$
& \cellcolor{RealizationHeader}SUP $\uparrow$
& \cellcolor{RealizationHeader}IMG-DINO $\uparrow$
& \cellcolor{SimulationHeader}PHYS $\uparrow$
& \cellcolor{SimulationHeader}STAB $\uparrow$
& \cellcolor{SimulationHeader}STAB $\uparrow$
& \cellcolor{EmbodiedHeader}TASK $\uparrow$
& \cellcolor{EmbodiedHeader}TASK $\uparrow$ \\
\midrule
\rowcolor{OursGray}
Full TACER
& \textbf{99.67} & \textbf{82.36} & \textbf{97.88} & \textbf{84.62} & \textbf{98.80} & \textbf{99.55} & \textbf{0.8466} & \textbf{96.67} & \textbf{93.33} & \textbf{85.00} & \textbf{71.67} & \textbf{60.00} \\
w/o Hierarchical Program
& 99.61 & 68.23 & 86.13 & 84.51 & 92.40 & 88.63 & 0.8178 & \textbf{96.67} & 78.33 & 72.50 & 55.00 & 42.50 \\
w/o Heterogeneous Asset Routing
& 95.18 & 79.46 & 95.32 & 60.68 & 97.20 & 98.13 & 0.6132 & 93.33 & 85.00 & 55.00 & 63.33 & 10.00 \\
w/o Staged Verification
& 99.11 & 76.85 & 92.46 & 83.31 & 85.60 & 89.42 & 0.8304 & 86.67 & 68.33 & 55.00 & 30.00 & 15.00 \\
w/o Local Refinement
& 99.52 & 62.16 & 80.46 & 84.29 & 77.40 & 81.27 & 0.7748 & 80.00 & 51.67 & 37.50 & 23.33 & 7.50 \\
\bottomrule
\end{tabular}}
\end{table}

\paragraph{Targeted edits versus additional attempts.}
To separate the benefit of feedback from the benefit of extra attempts,
we use a 50-case subset of Embodied-100 to compare resampling a whole scene with
editing only assets, only placements, or both (Table~\ref{tab:refine_task}).
The four strategies have the same additional budgets. Retry-only keeps the best
candidate under the same verifier, but does not use the failure report to choose
the next change. All five rows use the Embodied-100 evaluation protocol (Appendix~\ref{app:embodied100}).

\begin{table}[htbp]
\centering\small
\caption{\textbf{Task completion on the refinement subset.} All strategies are evaluated on the same 20 rigid and 30 articulated cases. The first row uses the initial scenes.}
\label{tab:refine_task}
\begin{tabular}{lcc}
\toprule
Strategy & Rigid (20 tasks) & Articulated (30 tasks) \\
\midrule
No local refinement & 5/20 & 2/30 \\
Retry-only & 7/20 & 6/30 \\
Asset-only & 10/20 & 12/30 \\
Layout-only & 11/20 & 8/30 \\
\rowcolor{OursGray}Full TACER & \textbf{14/20} & \textbf{18/30} \\
\bottomrule
\end{tabular}
\end{table}

Resampling helps on both task families. Asset edits are particularly useful for
articulated tasks: changing a placement cannot repair a joint or its collision
geometry. Layout edits, in turn, can clear space around a usable asset without
rebuilding it. Allowing both types of edit yields seven more rigid completions
and twelve more articulated completions than retry-only. Sampling, per-case
budgets, and intermediate checks are in Appendix~\ref{app:refine_ablation}.

\subsection{Downstream Applications in Simulation}
\label{sec:exp_additional}
\label{sec:exp_policy}
\label{sec:exp_multisupport}

\paragraph{Embodied data generation and policy learning.}
Using M2T2~\citep{yuan2023m2t2}, cuRobo, and Isaac Sim in TACER scenes, we collect
303 successful screwdriver-to-tray demonstrations, including recovery trajectories
(Figure~\ref{fig:downstream_demonstrations}). On ten held-out augmented instances
(Table~\ref{tab:policy_results}), fine-tuning $\pi_{0.5}$~\citep{physicalintelligence2025pi05}
raises completion from 0/10 to 5/10 and lifting from 4/10 to 8/10;
BC-RNN, trained using robomimic~\citep{mandlekar2022robomimic} with recovery data,
completes 1/10 tasks.
These results support task-specific policy learning;
Appendices~\ref{app:policy_demonstrations}--\ref{app:policy_evaluation} detail
data collection, splits, training, and evaluation.

\begin{figure}[!htbp]
    \centering
    \includegraphics[width=0.95\linewidth]{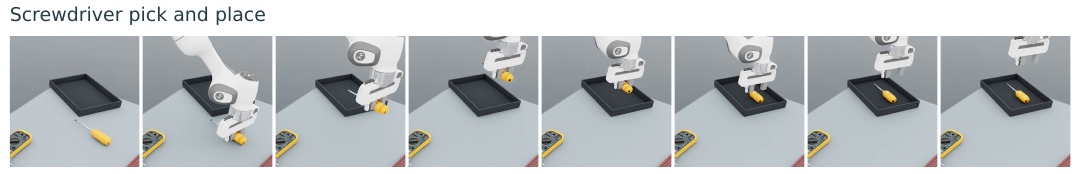}
    \vspace{-6pt}
    \caption{\textbf{Screwdriver-to-tray demonstration.} From grasp to placement.}
    \label{fig:downstream_demonstrations}
    \vspace{-4pt}
\end{figure}

\begin{table}[H]
\centering
\caption{\textbf{Policy results.} Successes/10 with separate evaluators
(Appendix~\ref{app:policy_evaluation}).}
\label{tab:policy_results}
\setlength{\tabcolsep}{2pt}
\renewcommand{\arraystretch}{1.0}
\small
\begin{tabular*}{\linewidth}{@{\extracolsep{\fill}}lcccc@{\hspace{7pt}}lcccc@{}}
\toprule
\multicolumn{5}{c}{\textit{(a) BC-RNN policy adaptation}}
& \multicolumn{5}{c}{\textit{(b) $\pi_{0.5}$ fine-tuning}} \\
\cmidrule(lr){1-5}\cmidrule(lr){6-10}
Model
& \cellcolor{EmbodiedHeader}\textbf{Success $\uparrow$}
& \cellcolor{SimulationHeader}\textbf{Reach $\uparrow$}
& \cellcolor{SimulationHeader}\textbf{Closure $\uparrow$}
& \cellcolor{SimulationHeader}\textbf{Lift $\uparrow$}
& Model
& \cellcolor{EmbodiedHeader}\textbf{Success $\uparrow$}
& \cellcolor{SimulationHeader}\textbf{Reach $\uparrow$}
& \cellcolor{SimulationHeader}\textbf{Closure $\uparrow$}
& \cellcolor{SimulationHeader}\textbf{Lift $\uparrow$} \\
\midrule
Fine-tuned & 0/10 & 4/10 & 8/10 & 1/10
& Original & 0/10 & 7/10 & 8/10 & 4/10 \\
\cellcolor{OursGray}FT + recovery & \cellcolor{OursGray}\textbf{1/10}
& \cellcolor{OursGray}\textbf{8/10} & \cellcolor{OursGray}\textbf{10/10}
& \cellcolor{OursGray}\textbf{3/10}
& \cellcolor{OursGray}Fine-tuned & \cellcolor{OursGray}\textbf{5/10}
& \cellcolor{OursGray}\textbf{8/10} & \cellcolor{OursGray}\textbf{9/10}
& \cellcolor{OursGray}\textbf{8/10} \\
\bottomrule
\end{tabular*}
\end{table}

\paragraph{Multi-support-surface extension.}
TACER arranges objects across shelves, raised platforms, and tabletops
(Appendix~\ref{app:multi_support}).

\subsection{Real-Robot Transfer}
\label{sec:exp_real_robot}

Can demonstrations from a generated scene improve a policy on the physical
workspace it represents? We test two tasks on a Franka FR3
(Figure~\ref{fig:real_robot}). In \emph{banana pick}, the robot must lift the
whole banana clear of the plate and hold it for at least 0.5\,s. In
\emph{apple-to-plate}, it must place the apple in the plate, release it, and
retreat while the apple rests stably in the plate. We score each rollout from
the fixed and wrist cameras.

\providecolor{rrReal}{HTML}{E07B39}\providecolor{rrTacer}{HTML}{1D6FB8}\providecolor{rrBase}{HTML}{B8B8B8}
\begin{figure}[t]
\centering
\resizebox{\linewidth}{!}{%
\begin{tikzpicture}[x=1in,y=1in,
  chev/.style={signal, signal to=east, signal from=west, minimum height=0.30in, inner sep=1pt, align=center, draw=none},
  chevfirst/.style={signal, signal to=east, minimum height=0.30in, inner sep=1pt, align=center, draw=none},
  rowlab/.style={font=\scriptsize\bfseries, rotate=90, anchor=south},
  barlab/.style={font=\tiny, anchor=east, text=black!75},
  val/.style={font=\tiny, anchor=west, text=black!75}]
\pgfmathsetmacro{\tw}{0.865}\pgfmathsetmacro{\th}{0.649}\pgfmathsetmacro{\gx}{0.07}\pgfmathsetmacro{\gy}{0.07}
\foreach \c/\col/\ttl/\sub [count=\k from 0] in {
  0/rrReal/{Real photograph}/{one phone photo},
  1/rrTacer/{TACER twin}/{no manual alignment},
  2/rrTacer/{Sim.\ demos}/{collected automatically},
  3/rrReal/{Real rollout}/{co-trained $\pi_{0.5}$}}{
  \ifnum\k=0
    \node[chevfirst, fill=\col!16, minimum width=\tw in+0.03in, anchor=west] at ({\c*(\tw+\gx)-0.01},0.19) {\scriptsize\textbf{\ttl}\\[-1pt]\tiny\color{black!65}\sub};
  \else
    \node[chev, fill=\col!16, minimum width=\tw in+0.05in, anchor=west] at ({\c*(\tw+\gx)-0.04},0.19) {\scriptsize\textbf{\ttl}\\[-1pt]\tiny\color{black!65}\sub};
  \fi
}
\begin{scope}\clip[rounded corners=2.5pt] ({0*(\tw+\gx)},{0}) rectangle ++(\tw,-\th);\node[inner sep=0pt, anchor=north west] at ({0*(\tw+\gx)},{0}) {\includegraphics[width=\tw in,height=\th in]{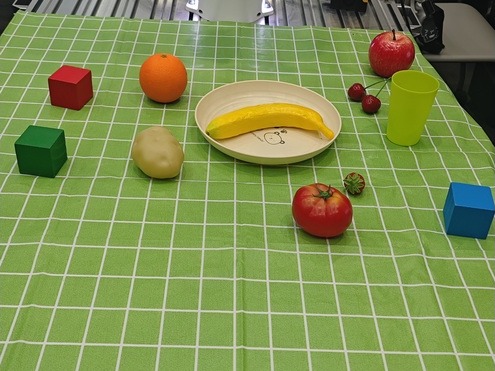}};\end{scope}
\begin{scope}\clip[rounded corners=2.5pt] ({1*(\tw+\gx)},{0}) rectangle ++(\tw,-\th);\node[inner sep=0pt, anchor=north west] at ({1*(\tw+\gx)},{0}) {\includegraphics[width=\tw in,height=\th in]{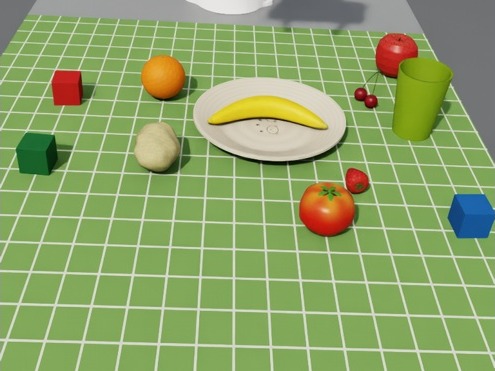}};\end{scope}
\begin{scope}\clip[rounded corners=2.5pt] ({2*(\tw+\gx)},{0}) rectangle ++(\tw,-\th);\node[inner sep=0pt, anchor=north west] at ({2*(\tw+\gx)},{0}) {\includegraphics[width=\tw in,height=\th in]{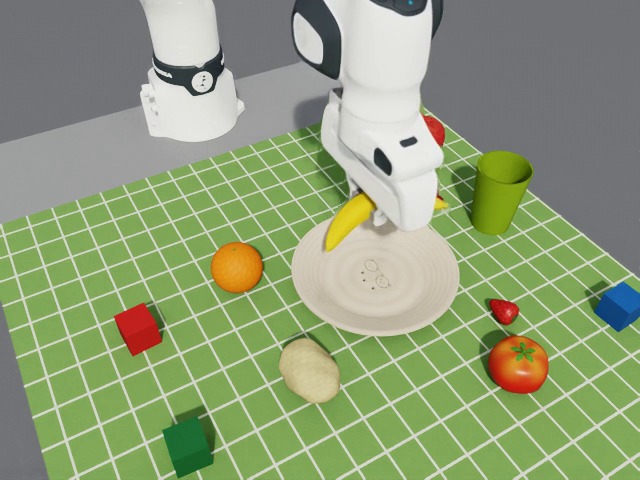}};\end{scope}
\begin{scope}\clip[rounded corners=2.5pt] ({3*(\tw+\gx)},{0}) rectangle ++(\tw,-\th);\node[inner sep=0pt, anchor=north west] at ({3*(\tw+\gx)},{0}) {\includegraphics[width=\tw in,height=\th in]{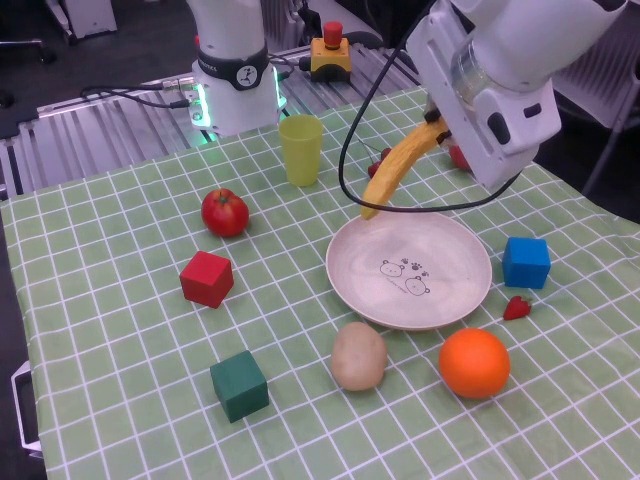}};\end{scope}
\node[rowlab] at (-0.025,{-0.5*\th}) {Banana pick};
\begin{scope}\clip[rounded corners=2.5pt] ({0*(\tw+\gx)},{-1*(\th+\gy)}) rectangle ++(\tw,-\th);\node[inner sep=0pt, anchor=north west] at ({0*(\tw+\gx)},{-1*(\th+\gy)}) {\includegraphics[width=\tw in,height=\th in]{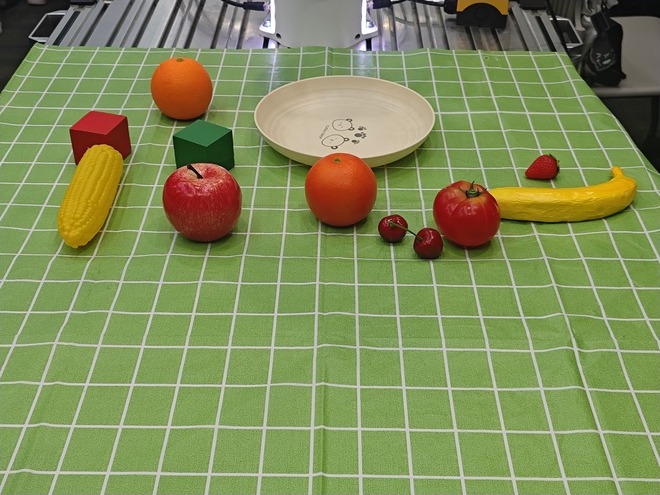}};\end{scope}
\begin{scope}\clip[rounded corners=2.5pt] ({1*(\tw+\gx)},{-1*(\th+\gy)}) rectangle ++(\tw,-\th);\node[inner sep=0pt, anchor=north west] at ({1*(\tw+\gx)},{-1*(\th+\gy)}) {\includegraphics[width=\tw in,height=\th in]{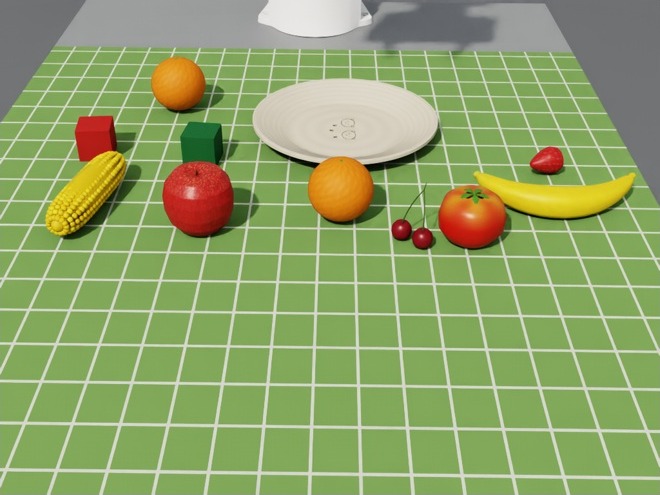}};\end{scope}
\begin{scope}\clip[rounded corners=2.5pt] ({2*(\tw+\gx)},{-1*(\th+\gy)}) rectangle ++(\tw,-\th);\node[inner sep=0pt, anchor=north west] at ({2*(\tw+\gx)},{-1*(\th+\gy)}) {\includegraphics[width=\tw in,height=\th in]{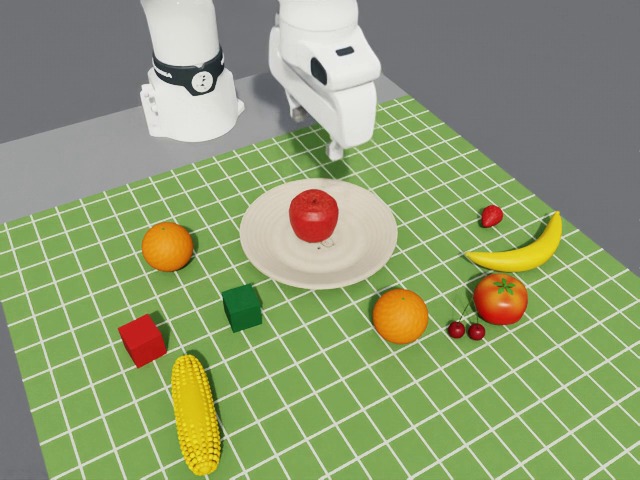}};\end{scope}
\begin{scope}\clip[rounded corners=2.5pt] ({3*(\tw+\gx)},{-1*(\th+\gy)}) rectangle ++(\tw,-\th);\node[inner sep=0pt, anchor=north west] at ({3*(\tw+\gx)},{-1*(\th+\gy)}) {\includegraphics[width=\tw in,height=\th in]{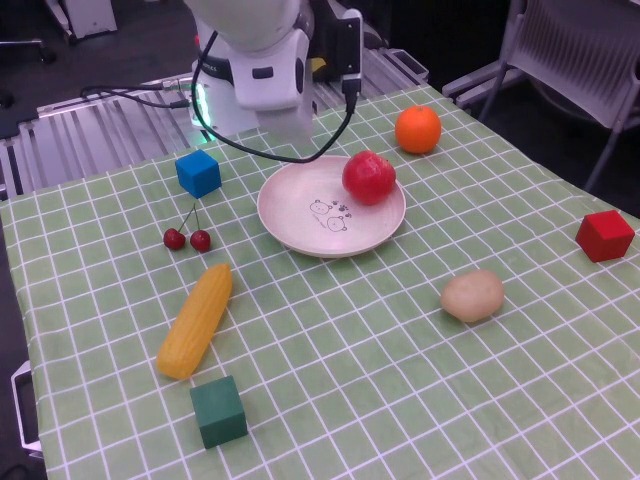}};\end{scope}
\node[rowlab] at (-0.025,{-1*(\th+\gy)-0.5*\th}) {Apple-to-plate};
\pgfmathsetmacro{\bx}{4*(\tw+\gx)+0.46}   
\pgfmathsetmacro{\bs}{0.092}              
\node[anchor=south, font=\scriptsize\bfseries] at ({\bx+0.46},0.20) {Real-robot success};
\node[anchor=north, font=\tiny, text=black!65] at ({\bx+0.46},0.185) {successes out of 10};
\foreach \r/\vb/\vr/\vt/\vc in {0/0/6/5/10, 1/0/4/4/9}{
  \pgfmathsetmacro{\yt}{-\r*(\th+\gy)-0.085}
  \foreach \i/\name/\v/\col in {0/Base/\vb/rrBase, 1/Real/\vr/rrReal, 2/TACER/\vt/rrTacer!45, 3/Real+TACER/\vc/rrTacer}{
    \pgfmathsetmacro{\y}{\yt-\i*0.145}
    \fill[black!6, rounded corners=1pt] (\bx,\y-0.05) rectangle ({\bx+10*\bs},\y+0.05);
    \ifdim \v pt>0pt \fill[\col, rounded corners=1pt] (\bx,\y-0.05) rectangle ({\bx+\v*\bs},\y+0.05); \fi
    \node[barlab] at ({\bx-0.03},\y) {\name};
    \node[val] at ({\bx+\v*\bs+0.01},\y) {\textbf{\v}};
  }
}
\end{tikzpicture}%
}
\caption{\textbf{Real-robot transfer.} Each row follows one task from a workspace photograph to a TACER twin, a simulated demonstration, and a rollout on the Franka FR3. Bars count successes on the same ten real layouts per task for the base policy and the three fine-tuning conditions.}
\label{fig:real_robot}
\end{figure}

\paragraph{From one photograph to training demonstrations.}
For each task, TACER builds a twin from one photograph of the real workspace
without manual alignment. In the twin, we vary the object position by up to
$\pm1$\,cm along each tabletop axis and the target yaw by up to $\pm10^\circ$.
Using M2T2, cuRobo, and Isaac Sim, we collect 125 simulated trajectories per
task. On the physical robot we collect 30 banana and 50 apple demonstrations
by teleoperation. We split each collection by whole trajectory before training
(Appendix~\ref{app:real_robot}).

\paragraph{Training and evaluation.}
We compare the $\pi_{0.5}$ base policy with three fine-tuning conditions:
real demonstrations only, TACER demonstrations only, and both sources together.
Simulation-only fine-tuning uses 60 banana and 100 apple trajectories; joint
training mixes equal numbers of real and simulated samples per batch.
For each task, all four policies attempt the same ten randomized real layouts
once each. The real layouts span a wider range than the training perturbations,
with maximum deviations of 2.5\,cm in position and $30^\circ$ in yaw.

\paragraph{Results.}
The base policy completes neither task. Training on TACER demonstrations alone
yields five banana picks and four apple placements in ten trials per task;
real demonstrations alone yield six and four. Adding TACER demonstrations to
the real data raises banana success from 6/10 to 10/10 and apple success from
4/10 to 9/10. The gain appears in both the lift-and-hold task and the placement
task, which also requires release and retreat.

\endgroup

\section{Conclusion}
\label{sec:conclusion}

TACER combines hierarchical programs with simulation-guided refinement to generate
tabletop scenes for interaction. TabletopAudit evaluates fidelity, geometry,
simulation validity, and robot execution, showing improved rigid and articulated
task success. TACER-11K and the downstream studies support demonstration collection
and policy learning, including transfer to a real robot. Future work includes complex mechanisms, deformable objects and fluids, such as chemistry-lab benches with liquids and flexible tubing, and larger-scale real-world evaluation.

\bibliography{iclr2027_conference}
\bibliographystyle{iclr2027_conference}

\appendix
\clearpage
\section*{Appendix Overview}

Appendices~\ref{app:implementation}--\ref{app:policy_data} cover method details,
TACER-11K, benchmark protocols, robot evaluation, and downstream studies.
Appendices~\ref{app:qualitative} and~\ref{app:limitations} report additional
baselines, qualitative comparisons, interaction sequences, and scope.

\section{Additional Method Details}
\label{app:implementation}

\subsection{Object Confirmation and Scene Relations}
\label{app:object_confirmation}

Small objects receive a focused localization pass over their predicted support
region (with one full-image retry if needed). Reconciliation matches candidates
to unused segmentation records by semantic identifier, name, or alias, requiring
a valid positive bounding box and usable mask; confirmed objects enter $O$, while
unresolved identities remain pending and are excluded downstream.

\paragraph{Relation inference and dependencies.}
\label{app:relation_construction}
The VLM infers directed relations from the image, confirmed objects, and supports
(Table~\ref{tab:method_relations}), using image left/right ($+x$ right) and
bottom/top ($+y$ front) as an initialization convention rather than calibrated
reconstruction. During construction, a coarse bounding-box verifier checks
directional ordering, proximity, vertical support gap (within $\epsilon=1.5$\,cm
and $>5\%$ footprint overlap), and container enclosure; these fast checks are
separate from the mesh-based benchmark predicates in
Appendix~\ref{app:tabletopaudit}. Support, containment, and attachment edges
form the dependency graph $D$, with cycles rejected and remaining relations
enforced during layout refinement.

\begin{table}[htbp]
    \centering
    \small
    \caption{\textbf{Core scene relations.} Relations are directed from subject to target.}
    \label{tab:method_relations}
    \begin{tabular}{@{}L{0.19\linewidth}L{0.55\linewidth}L{0.20\linewidth}@{}}
        \toprule
        Relation & Meaning & Assembly order \\
        \midrule
        On top of & Subject rests on the target's supporting surface. & Target first \\
        Inside & Subject is contained within the target. & Target first \\
        Left of & Subject lies to the left of the target. & Unconstrained \\
        In front of & Subject lies toward the front of the target. & Unconstrained \\
        Near & Subject and target are spatially close. & Unconstrained \\
        \bottomrule
    \end{tabular}
\end{table}

\subsection{Asset Construction and Physical Preparation}
\label{app:asset_preparation}

Rules filter eligible asset routes by semantics, dimensions, articulation, and
context; the VLM ranks them, trying at most three routes per chain with
TRELLIS~\citep{xiang2025trellis} last when enabled (Table~\ref{tab:asset_routing}).
Assets use metric $Z$-up coordinates and retain scale, canonical transform, mass,
inertia, and collision geometry (five-wall proxies for containers; convex
decomposition or hulls for other rigid assets; valid URDF links, joints, axes,
and limits for articulated assets). Default construction and repair budgets allow
at most 3 asset routes per chain, 3 code-regeneration and 3 checker-directed
repair attempts, 3 rounds each of scene-code and selective-object repair, and 3
layout-optimization iterations.

\begin{table}[htbp]
    \centering
    \footnotesize
    \caption{\textbf{Asset routes by object requirement.} Eligible routes are ranked per object.}
    \label{tab:asset_routing}
    \begin{tabular}{@{}L{0.25\linewidth}L{0.37\linewidth}L{0.30\linewidth}@{}}
        \toprule
        Object requirement & Candidate routes & Fallback \\
        \midrule
        Common object & Retrieval & Rigid code when applicable, then image-to-3D \\
        Irregular or organic object & Retrieval & Image-to-3D \\
        Regular rigid geometry & Rigid code or retrieval & Image-to-3D \\
        Movable parts & Articulated code; compatible retrieval or explicit composite construction & Image-to-3D, subject to articulation checks \\
        Thin or sheet-like object & Thin-surface construction & Image-to-3D \\
        Composite apparatus & Specified articulated or rigid construction & Retrieval, then image-to-3D \\
        \bottomrule
    \end{tabular}
\end{table}

\subsection{Verification Criteria}
\label{app:stage_gates}

All checks in Table~\ref{tab:method_verification} must pass. Stage~3 uses
bounding-box collision proxies; final verification uses prepared asset collision
geometry. Missing evidence leaves a check unresolved, and revisiting an earlier
stage invalidates downstream checks.

\begin{table}[htbp]
    \centering
    \footnotesize
    \caption{\textbf{Stage-specific verification criteria.}}
    \label{tab:method_verification}
    \begin{tabular}{@{}L{0.21\linewidth}L{0.72\linewidth}@{}}
        \toprule
        Stage & Required checks \\
        \midrule
        Object discovery & Valid confirmed objects and relations; unresolved candidates excluded. \\
        Asset construction & Valid visual and collision geometry (including mesh connectivity and visual--collision consistency), canonical poses, and required physical and articulated representations. \\
        Scene assembly & Executable program, valid bindings and dependencies, support and layout checks, sampled articulation clearance, and local physical checks. \\
        Final verification & Object completeness, support contact, spatial relations, articulation clearance, settling and perturbation tests, and consistency of the resulting scene and verification records. \\
        \bottomrule
    \end{tabular}
\end{table}

\paragraph{Physics and articulation checks.}
Drake runs at a 1\,ms timestep for a 0.5\,s Stage~3 rollout. Final verification
runs 2\,s of settling, followed by an independent settling pass plus a 0.05\,m/s
horizontal velocity impulse along $+x$ or $+y$ and 1\,s of simulation.
Table~\ref{tab:builder_physics_defaults} lists motion rejection thresholds
(separate from the Isaac Sim benchmark in Appendix~\ref{app:embodied100});
angular-speed rejection requires at least $2^\circ$ (Stage~3) or $1^\circ$
(final) rotation activity. Articulation clearance samples seven evenly spaced
joint fractions (continuous joints over $[0,\pi]$) with a 2\,mm link/environment
AABB overlap tolerance and requires $\geq 25\%$ base-footprint support coverage
with at most 2\,cm gap.

\begin{table}[htbp]
\centering
\small
\caption{\textbf{Default generation-verifier motion thresholds.} Reaching a
threshold rejects the candidate.}
\label{tab:builder_physics_defaults}
\begin{tabular}{lcc}
\toprule
Measurement & Stage 3 proxy & Final verification \\
\midrule
Settling linear / angular speed & 0.05\,m/s / 0.50\,rad/s & 0.01\,m/s / 0.10\,rad/s \\
Planar displacement / rotation change & 3\,cm / $15^\circ$ & 2\,cm / $10^\circ$ \\
Post-perturbation displacement / rotation & -- & 5\,cm / $20^\circ$ \\
\bottomrule
\end{tabular}
\end{table}

\subsection{Simulation-Guided Refinement}
\label{app:repair_acceptance}

Algorithm~\ref{alg:tacer_repair_replay} formalizes deterministic and
model-proposed refinement under fixed requirements $G$, capabilities $\mathcal C$,
and settings $\Pi$. A candidate edit is accepted only if execution completes,
verification improves (new convergence, higher visual critic score, fewer
blocking issues or affected objects, better simulation evidence, or resolution
of targeted issue $I$), and no score, issue-count, or simulation regression
occurs; rejected edits are recorded and rolled back. Deterministic
final-assembly physics repairs require valid layout, stability, articulation
clearance, and all stage gates before final acceptance.

\begin{algorithm}[htbp]
\caption{Simulation-guided refinement and final verification}
\label{alg:tacer_repair_replay}
\footnotesize
\begin{minipage}{0.97\linewidth}
\textbf{Input:} program $P_0$, requirements $G$, dependencies $D_0$,
required capabilities $\mathcal{C}$, settings $\Pi$, budget $K$.\\
\textbf{Output:} verified $(P^\star,S^\star,E^\star)$ or an unresolved result;
both retain refinement history.\\[2pt]
\begin{tabbing}
000:\=00\=00\=00\=\kill
1:\> Compile $(P_0,D_0)$; return unresolved if compilation fails. \\
2:\> Execute and verify under $(G,\mathcal{C},\Pi)$ to initialize $(P_0,S_0,E_0)$. \\
3:\> $t\leftarrow0$ \\
4:\> \textbf{for} $k=1,\ldots,K$ \textbf{do} \\
5:\>\> Attribute violations $I_t$ to assets or scene instructions; break if all checks pass. \\
6:\>\> Propose an edit and compile candidate $(\widehat P,\widehat D)$. \\
7:\>\> \textbf{if} compilation fails \textbf{then} record rejection; \textbf{continue}. \\
8:\>\> Re-execute affected stages and renew downstream checks to obtain $(\widehat S,\widehat E)$. \\
9:\>\> Record the edit, verification results, and candidate acceptance decision. \\
10:\>\> \textbf{if} accepted \textbf{then} set $(P_{t+1},D_{t+1},S_{t+1},E_{t+1})$ to the candidate; $t\leftarrow t+1$. \\
11:\>\> \textbf{else} restore the last accepted program and scene. \\
12:\> \textbf{end for} \\
13:\> Renew prerequisite checks; return unresolved if required checks remain unsatisfied. \\
14:\> Assemble from the accepted program and rerun final scene verification. \\
15:\> \textbf{if} all stage criteria pass and scene and evidence are consistent \\
\>\> \textbf{then return} $(P^\star,S^\star,E^\star)$; \textbf{else return} unresolved result.
\end{tabbing}
\end{minipage}
\end{algorithm}

\paragraph{Choosing the repair level.} Table~\ref{tab:failure_mapping} maps a failed check to the first edit. Across the 500 Image-track runs, the verifier triggered 1,174 layout edits and 329 asset edits. Each edit follows the same acceptance and rollback rule (Algorithm~\ref{alg:tacer_repair_replay}).

\begin{table}[htbp]
\centering\small
\caption{\textbf{Failure types and the edit tried first.}}
\label{tab:failure_mapping}
\begin{tabular}{ll}
\toprule
Failure reported by verification & Edit tried first \\
\midrule
Invalid geometry or physical representation & Asset repair or replacement \\
No stable pose in isolated single-asset tests & Asset repair or replacement \\
Floating above or penetrating the declared support & Layout: adjust placement height \\
Placement outside the support region & Layout: move into the region \\
Overlap between individually accepted objects & Layout: move one object \\
Violated spatial relation or articulation clearance & Layout: revise the placement instruction \\
\bottomrule
\end{tabular}
\end{table}

\subsection{Ablation Configurations}
\label{app:ablation_configurations}

The four component ablations modify construction while keeping independent
evaluation (Appendices~\ref{app:tabletopaudit}--\ref{app:embodied100}) unchanged:
\textit{w/o hierarchical program} replaces scene-code execution with direct
incremental scene-graph layout;
\textit{w/o heterogeneous asset routing} restricts construction to single-attempt
retrieval without route ranking or image-to-3D fallback;
\textit{w/o staged verification} runs one round without intermediate checks or
the visual critic; and
\textit{w/o local refinement} disables scene-code, selective-object, pose-only,
and final-assembly repair budgets.

\subsection{Generation Cost and Verification Pass Rate}
\label{app:cost}
We run all 500 Image-track inputs of TabletopAudit using the generation-time checks in Section~\ref{sec:method_harness} and Appendices~\ref{app:stage_gates}--\ref{app:repair_acceptance}. Failures and runs that exceed the 40-minute budget count as non-passes (Table~\ref{tab:cost}).

\begin{table}[htbp]
\centering\small
\caption{\textbf{Verification pass rate and generation cost} on all 500 Image-track inputs.}
\label{tab:cost}
\begin{tabular}{lr}
\toprule
Metric & Result \\
\midrule
All checks passed before refinement & 184/500 (36.8\%) \\
All checks passed after refinement & \textbf{360/500 (72.0\%)} \\
Mean refinement rounds per input & 3.2 \\
Mean end-to-end time: passing scenes / all inputs & 21.37 / 25.21 min \\
Mean asset-generation time (passing scenes) & 9.38 min \\
Drake placement checks per passing scene: calls / time & 71 / 17.58 s \\
Drake single-asset stable-pose checks per passing scene: calls / time & 10 / 14.28 s \\
Input / output tokens per input & 283.3K / 38.4K \\
Model cost per input / per passing scene & USD 1.36 / 1.89 \\
\bottomrule
\end{tabular}
\end{table}

Times and Drake call counts average over the 360 passing scenes; Drake times are cumulative per scene. Refinement rounds exclude initial construction (inputs that need no refinement count as zero) and, like token counts, average over all 500 inputs. Model costs include failures and retries, are amortized over the 500 inputs or the 360 passing scenes, and cover the calls that generate and repair asset code. Local execution and simulation compute are not monetized. Prices follow Kimi-K3 at CNY 20/100 per million input/output tokens and CNY 7 per USD, without cache discounts. All main-table results use each method's final scene; TACER outputs that do not pass every check are evaluated without filtering.

\subsection{Refinement Levels versus Additional Retries}
\label{app:refine_ablation}
\paragraph{Protocol.} We sample 20 rigid and 30 articulated cases from Embodied-100 in proportion to the nine domains, stratifying by object count within each domain. No local refinement, asset-only, layout-only, and full TACER start from the same initial scene for each case; asset-only freezes placement transforms, and layout-only freezes assets. Retry-only generates fresh candidates from the original input and selects the best with the verifier. All four strategies share the same additional per-case limits: 120 model calls, 80 asset operations, four candidate evaluations or replay validations, and three hours of execution (including failed attempts). Table~\ref{tab:refine_intermediate} reports intermediate metrics under the Embodied-100 protocol (Appendix~\ref{app:embodied100}); Table~\ref{tab:refine_task} reports task completion.

\begin{table}[htbp]
\centering\small
\setlength{\tabcolsep}{4.5pt}
\caption{\textbf{Intermediate fidelity, quality, and simulation validity of refinement variants} on the 50-case subset (pass rate \% for CNT--COL; successes / tasks for PHYS and STAB).}
\label{tab:refine_intermediate}
\label{tab:refine_fidelity}
\label{tab:refine_sim}
\begin{tabular}{lccccc|ccc}
\toprule
Method & CNT & REL & PLC & ATR & COL & Rigid PHYS & Rigid STAB & Artic.\ STAB \\
\midrule
No local refinement & 98.98 & 62.30 & 80.48 & 77.54 & 78.00 & 16/20 & 10/20 & 11/30 \\
Retry-only & 99.18 & 67.02 & 84.82 & 80.21 & 82.00 & 17/20 & 12/20 & 15/30 \\
Asset-only & 98.98 & 67.02 & 83.95 & 83.96 & 84.00 & 18/20 & 14/20 & 20/30 \\
Layout-only & 99.39 & 76.44 & 92.62 & 78.61 & 92.00 & 18/20 & 16/20 & 18/30 \\
Full TACER & \textbf{99.59} & \textbf{85.34} & \textbf{97.83} & \textbf{84.49} & \textbf{98.00} & \textbf{19/20} & \textbf{19/20} & \textbf{26/30} \\
\bottomrule
\end{tabular}
\end{table}

\section{TACER-11K Dataset Details}
\label{app:tacer11k}

Table~\ref{tab:tacer11k_composition} summarizes corpus-level complexity across
the 11,399 accepted scenes; per-environment scene and interactive-asset counts
are shown in Figure~\ref{fig:tacer11k_statistics}(a). Original objects belong to
the input layout before interactive augmentation, final objects are counted after
replacement and insertion, and free-area ratio is unoccupied tabletop area divided
by valid placement-zone area.

\begin{table}[htbp]
    \centering
    \footnotesize
    \caption{\textbf{TACER-11K scene composition and complexity} over 11,399 scenes across 9 environments.}
    \label{tab:tacer11k_composition}
    \begin{tabular}{@{}L{0.47\linewidth}L{0.27\linewidth}L{0.18\linewidth}@{}}
        \toprule
        Quantity & Value & Unit or scope \\
        \midrule
        Original objects per scene & mean 9.51; median 9 & objects \\
        Final objects per scene & mean 12.50; median 11 & range 5--29 \\
        Interactive objects per scene & mean 4.40; median 5 & range 1--6 \\
        Free tabletop area ratio & median 0.749 & per scene \\
        \bottomrule
    \end{tabular}
\end{table}

\section{TabletopAudit Evaluation Protocol}
\label{app:tabletopaudit}

TabletopAudit scores final scene submissions independently of their construction;
robot execution is specified in Appendix~\ref{app:embodied100}.

\subsection{Benchmark Composition}
\label{app:benchmark_composition}

TabletopAudit comprises 500 cases evenly distributed across the nine domains
(56 cases each for bathroom vanity, coffee table, dressing table, laboratory
tabletop, and workshop tabletop; 55 cases each for dining table, gaming tabletop,
kitchen counter, and office table). The 333 MesaTask cases retain reference
renders and layout annotations, while the 167 new cases pair written
specifications with GPT-image-2 references in a matched visual style. Every pair
is manually verified for inventory, attribute, relation, and placement consistency;
Image-track requirements cover visible, unambiguous content. The semantic
annotations contain 4,835 count, 2,000 object-relation, 4,739 placement, and
1,663 deduplicated attribute requirements, plus one access-clearance requirement
per case.

\subsection{Metric Definitions}
\label{app:metric_definitions}

\paragraph{Input fidelity.}
\texttt{CNT} tests whether the number of submitted objects matching canonical
category $k_r$ satisfies exact, lower-bound, or upper-bound quantifier $Q_r$.
\texttt{REL} evaluates deterministic yaw-rotated OBB predicates (in the evaluator
frame with $-y$ front and zero margin, distinct from construction tolerances in
Appendix~\ref{app:object_confirmation}) between subjects of category $k_s$ and
anchors of category $k_a$, counting unique subjects by default (or one-to-one /
valid pairs when specified) against $Q_r$.
\texttt{PLC} evaluates support and containment predicates: \texttt{on\_top}
requires a bottom-to-top gap in $[-0.25,1.0]$\,cm, $\geq 20\%$ footprint
coverage, and support normal within $15^\circ$ of $+z$; \texttt{inside} requires
$\geq 95\%$ footprint and vertical-range coverage by the usable inner volume
(missing inner geometry yields \texttt{unknown}).
\texttt{ATR} passes when at least one matching object satisfies all requested
visible attributes as judged by Kimi-K3 on fixed front and front-right
object-only renders; missing renders or ambiguous attributes yield
\texttt{unknown}.

\paragraph{3D scene quality and appearance.}
Table~\ref{tab:tabletopaudit_geometry_metrics} defines the mesh-based quality
metrics (transformed meshes are required; bounding boxes cannot substitute).
\texttt{COL} and \texttt{SUP} apply to both tracks; \texttt{EDGE} and
\texttt{CLR} are Text-only. Image-track appearance metrics evaluate fixed
front-view renders without best-view selection using LPIPS-VGG, DINOv2 ViT-L/14
with four register tokens~\citep{darcet2024registers}, and CLIP ViT-L/14 (cosine
similarity).

\begin{table}[htbp]
    \centering
    \footnotesize
    \caption{\textbf{3D Scene Quality metrics and their aggregation units.}}
    \label{tab:tabletopaudit_geometry_metrics}
    \begin{tabular}{@{}L{0.11\linewidth}L{0.16\linewidth}L{0.65\linewidth}@{}}
        \toprule
        Metric & Unit & Pass condition \\
        \midrule
        \texttt{COL} & scene & No non-exempt object pair remains in FCL mesh collision after a 5\,mm decontact shift away from the mean contact point; declared support contacts require structure-backed evidence to be exempted. \\
        \texttt{SUP} & object & Downward mesh rays yield $\geq 3$ contact points on the selected support with signed gaps in $[-0.25,1.0]$\,cm, and the mesh centroid projects inside their contact hull. \\
        \texttt{EDGE} & object & Sampled object-mesh points project within the tabletop polygon with nonnegative margin and downward rays confirm the tabletop region. \\
        \texttt{CLR} & access req. & At least one matching candidate has an obstacle-free 10\,cm planar approach corridor (yaw-oriented footprint with 2\,cm lateral margin and 2\,cm clearance). \\
        \bottomrule
    \end{tabular}
\end{table}

\subsection{Scoring and Shared Evaluation Settings}
\label{app:scoring}
\label{app:evaluation_settings}

Each applicable unit receives \texttt{pass}, \texttt{fail}, or \texttt{unknown}
(missing geometry, unresolved categories, invalid renders, or interrupted runs);
inapplicable units are excluded. Main tables report
$\operatorname{PassRate}=n_{\mathrm{pass}}/(n_{\mathrm{pass}}+n_{\mathrm{fail}}+n_{\mathrm{unknown}})$,
micro-averaged over requirements (\texttt{CNT}/\texttt{REL}/\texttt{PLC}/\texttt{ATR}/\texttt{CLR}),
scenes (\texttt{COL}), or objects (\texttt{SUP}/\texttt{EDGE}), while image
metrics average cases with valid front-view evidence. Tracks, domains, and
rigid/articulated gates remain separate (cumulative gates require all preceding
gates to pass; method-level N/S denotes unsupported capability). All runs freeze
cases, thresholds, cameras, evaluator model versions, and seeds, canonicalizing
submissions to centimeters ($+Z$ up, $+X$ right, $-Y$ front) with complete
inventories, poses, mesh references, support/container geometry, and instance
masks; construction histories are not required.

\section{Simulation and Robot Evaluation}
\label{app:embodied100}

All methods share the robot/gripper, base pose, collision configuration, candidate
budgets, planner settings, seeds, and retry limits. Planning permits up to two
attempts with a 2\,s timeout per candidate and segment (up to eight candidates),
and execution is capped at 60\,s simulated time.

\subsection{Task Composition and Evaluation Stages}

\begin{figure}[htbp]
    \centering
    \includegraphics[width=0.80\linewidth]{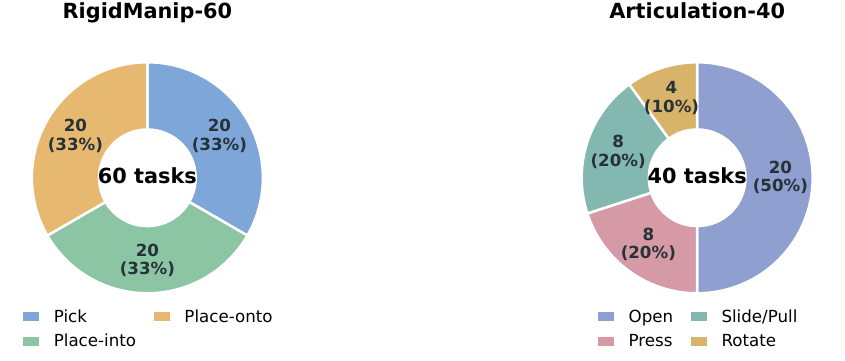}
    \caption{\textbf{Task-family composition of Embodied-100.} RigidManip-60 uses
    equal quotas for three rigid task families, while Articulation-40 emphasizes
    opening and retains three additional interaction families.}
    \label{fig:embodied100_composition}
\end{figure}

RigidManip-60 contains 20 cases each of Pick, Place-into, and Place-onto;
Articulation-40 contains 20 Open, 8 Press, 8 Slide/Pull, and 4 Rotate cases
(Figure~\ref{fig:embodied100_composition}). The 100 disjoint cases span all nine
domains (workshop 15, dining 13, laboratory 13, gaming 12, kitchen 12, office 10,
coffee 9, dressing 9, bathroom 7), with manual review of task semantics, target
identity, clutter, and placement plausibility. Table~\ref{tab:embodied100_protocol}
lists the ordered cumulative gates (scored per Appendix~\ref{app:scoring}).

\begin{table}[htbp]
\centering
\footnotesize
\caption{\textbf{Embodied-100 gates.} Track-specific success conditions are detailed below.}
\label{tab:embodied100_protocol}
\begin{tabular}{@{}L{0.18\linewidth}L{0.13\linewidth}L{0.61\linewidth}@{}}
\toprule
Track & Gate & Passing condition \\
\midrule
Common & \texttt{LOAD} & Scene, robot, target, and required RGB-D observations instantiate. \\
& \texttt{PHYS} & At least one zero-action step completes without exception or premature termination. \\
& \texttt{STAB} & Target passes the settling thresholds (Table~\ref{tab:embodied100_stability}). \\
\midrule
RigidManip-60 & \texttt{GRASP} & At least one target-OBB grasp fits the gripper. \\
& \texttt{REACH} & A candidate pregrasp passes collision-aware IK. \\
& \texttt{PLAN} & A surviving candidate has a planned pregrasp--grasp--lift trajectory. \\
& \texttt{PICK} & Physical contact, grasp, lift, and hold thresholds pass. \\
& \texttt{TASK} & Pick or placement satisfies the task-specific conditions below. \\
\midrule
Articulation-40 & \texttt{POSE} & A valid contact/action definition follows the joint axis and task goal. \\
& \texttt{REACH} & A candidate passes geometry precheck and collision-aware IK. \\
& \texttt{PLAN} & A surviving candidate has a planned precontact--contact--action trajectory. \\
& \texttt{MOVE} & Executed joint motion satisfies the prescribed goal/tolerance check. \\
& \texttt{TASK} & Goal attainment, measured contact/timing, and base-drift conditions pass. \\
\bottomrule
\end{tabular}
\end{table}

\subsection{Simulator and Target-Stability Protocol}
\label{app:target_stability}

The target is released from its submitted pose at zero velocity under PhysX
dynamics (Table~\ref{tab:embodied100_stability}), completing without simulator
exceptions. Clutter collisions remain enabled throughout target settling and
execution for all methods under the same collision-geometry inspection and
correction rules.

\begin{table}[htbp]
\centering\small
\caption{\textbf{Frozen simulator configuration and target-stability thresholds.} Velocity limits are evaluated over the final 0.5\,s.}
\label{tab:embodied100_stability}
\begin{tabular}{lc}
\toprule
Quantity & Setting or acceptance threshold \\
\midrule
Physics timestep / decimation / rate & $1/120$\,s / 2 / 60\,Hz \\
Settling rollout / window & 2.0\,s (240 physics steps) / final 0.5\,s \\
Target translation / rotation & $\leq 5$\,mm / $\leq 1^\circ$ \\
Max settling linear / angular speed & $\leq 0.01$\,m/s / $\leq 0.1$\,rad/s \\
Max tabletop penetration / overhang & $\leq 2$\,mm / $\leq 5$\,mm \\
\bottomrule
\end{tabular}
\end{table}

\subsection{RigidManip-60}

\paragraph{Grasp, planning, and pick.}
Up to eight target-OBB grasps (closing extent plus 4\,mm clearance within the
Franka Panda's 80\,mm opening) are paired with 12\,cm offset pregrasps. cuRobo
solves collision-aware IK and plans pregrasp--grasp--12\,cm lift (excluding the
target during pregrasp and attaching a target proxy for lift), with clutter
collisions enabled in PhysX execution replay for all methods. \texttt{PICK}
requires finger--target contact $>0.25$\,N, final gripper width strictly in
$(2,78)$\,mm, $\geq 8$\,cm lift, and a continuous 0.5\,s hold at 8--13\,cm above
settled height (speed $\leq 0.05$\,m/s, joint error $\leq 0.12$\,rad). This
defines Pick \texttt{TASK}; placement tasks continue through transport, release,
and retreat.

\paragraph{Placement success.}
Place-into requires the complete target bounding volume inside the reviewed cavity
(1\,mm tolerance; slot configuration: 3\,mm position, 0.05\,rad orientation).
Place-onto requires the complete projected footprint within the support region
(1\,mm boundary tolerance, bottom height error $\leq 8$\,mm). Both require at
least 0.5\,s post-release with linear speed $\leq 0.05$\,m/s, with containment or
support and stability verified at every frame of the post-release window rather
than only at the final frame.

\subsection{Articulation-40}
\label{app:articulation_protocol}

\texttt{POSE} constructs eight yaw variants of precontact, contact, and action
endpoints from the contact region and repaired URDF joint axis; non-contact
geometry prechecks precede collision-aware IK and cuRobo planning, and
\texttt{MOVE} executes the trajectory in PhysX against the joint goal and
tolerance. \texttt{TASK} requires 1.0\,s continuously within the case-specific
goal tolerance during the designated operation phase, with task-specific retention
checks (\texttt{Press} must stay at the target while pressed and may rebound after
release), measured contact $>0.25$\,N no later than goal attainment, and base
drift $\leq 1$\,cm.

\section{Downstream Applications}
\label{app:policy_data}

\subsection{Task, Scene Pool, and Demonstration Generation}
\label{app:policy_demonstrations}

\begin{figure}[!htbp]
    \centering
    \includegraphics[width=0.92\linewidth]{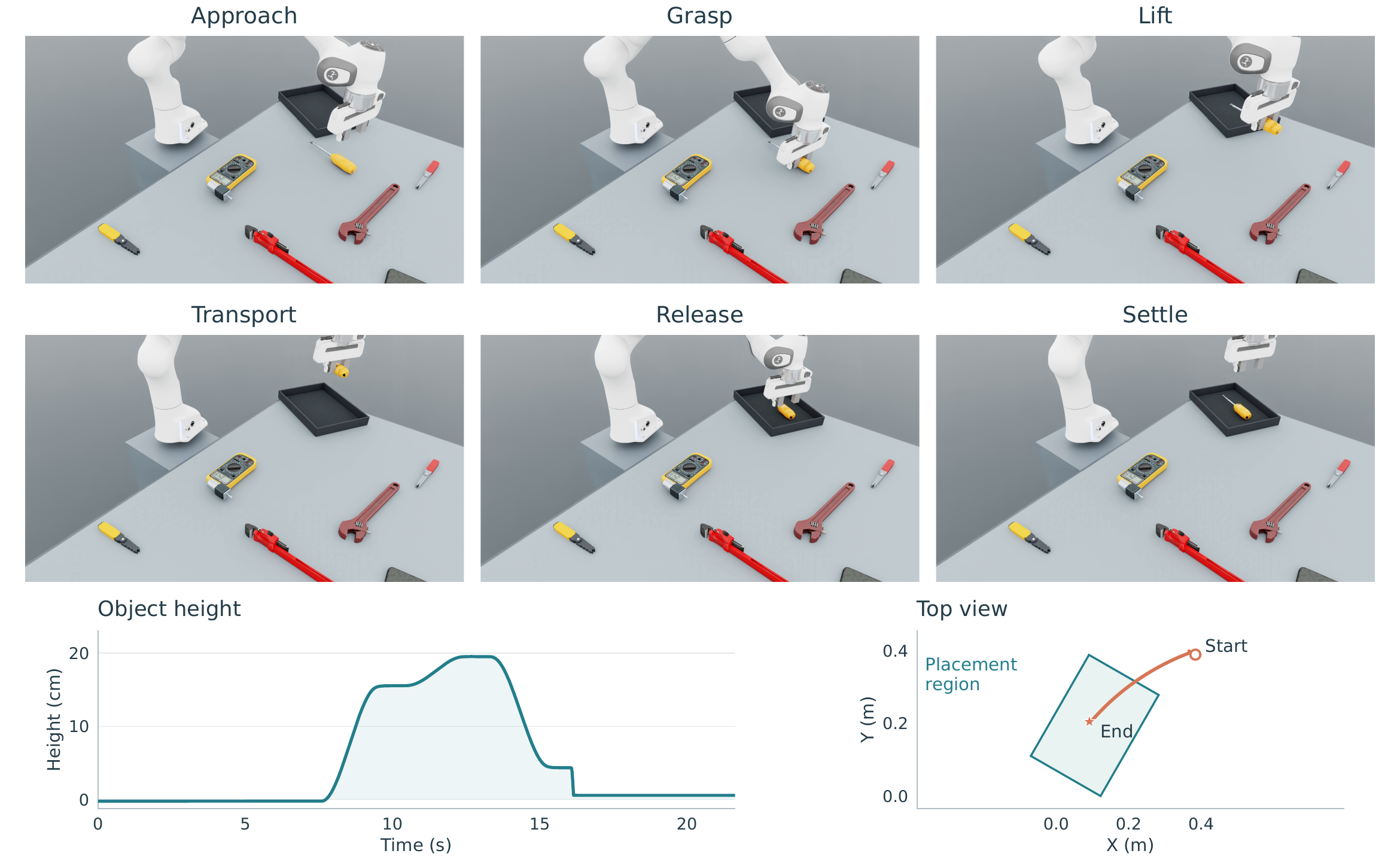}
    \caption{\textbf{A screwdriver-to-tray manipulation sequence.}
    Top: six stages from approach to settling. Bottom: object height over time and
    the top-view path relative to the placement region.}
    \label{fig:downstream_trajectory}
\end{figure}

The screwdriver-to-tray candidate pool comprises 154 workbench scenes (37 sparse,
35 standard, 42 busy, 40 crowded), 20 screwdrivers, and 12 trays; 214 of 240
screwdriver/tray pairs fit at least one usable tray region with 20\,mm clearance.
For each scene, M2T2 proposes grasps from three views (selecting up to nine
collision-free candidates) and cuRobo plans a nine-stage trajectory
(\texttt{pregrasp} $\to$ \texttt{grasp} $\to$ \texttt{close} $\to$ \texttt{lift} $\to$ \texttt{transport} $\to$ \texttt{lower} $\to$ \texttt{release} $\to$ \texttt{retreat} $\to$ \texttt{settle})
in Isaac Sim 6.0.1 with the tray fixed. A trajectory is accepted if maximum lift
$h_{\mathrm{lift}}\ge 0.10$\,m, final collision footprint lies within the usable
tray region with 2\,mm tolerance, bottom offset is in $[-4,15]$\,mm, and terminal
speed $\lVert v_T\rVert_2\le 0.10$\,m/s (Figure~\ref{fig:downstream_trajectory}).

\subsection{Training Data, Policy Setup, and Evaluation}
\label{app:policy_training}
\label{app:policy_evaluation}

Table~\ref{tab:policy_dataset_stats} summarizes the 303 demonstrations (20\,Hz);
the 51 recovery trajectories are used only for BC-RNN recovery ablation.
\textbf{BC-RNN} (robomimic~\citep{mandlekar2022robomimic}) uses a 256-unit GRU
and two 256-unit MLP layers on a 41-D proprioceptive/object/phase state to predict
seven joint-target residuals and one gripper command (10-step sequences, Adam
$10^{-4}$, batch 128).
\textbf{$\pi_{0.5}$} fine-tunes the pretrained OpenPI base model on exterior and
wrist $224\times224$ RGB views plus 8-D joint/gripper state with a 16-step action
horizon (``Pick up the screwdriver and place it in the tray.''; 20,000 AdamW
steps, batch 32, peak LR $5\times10^{-5}$ with 1,000-step warmup, EMA 0.999,
clean episodes only).
Evaluation uses ten held-out augmented instances (four sparse, three busy, three
crowded). In Table~\ref{tab:policy_results}, Reach, Closure, and Lift ($\ge 0.10$\,m)
are independent diagnostics; Success requires finite execution, full-footprint
containment, height tolerance, and low terminal velocity (plus release completion
for $\pi_{0.5}$).

\begin{table}[htbp]
\centering\small
\caption{\textbf{Demonstration data splits.} Recovery data are excluded from the clean subset.}
\label{tab:policy_dataset_stats}
\begin{tabular}{lrrrrr}
\toprule
Dataset & Train & Validation & Test & Total & Frames \\
\midrule
Full dataset (clean / recovery) & 283 (232 / 51) & 10 & 10 & 303 & 408,986 \\
Clean subset & 232 & 10 & 10 & 252 & 335,958 \\
\bottomrule
\end{tabular}
\end{table}

\subsection{Multi-Support-Surface Extension}
\label{app:multi_support}

\begin{figure}[htbp]
    \centering
    \includegraphics[width=0.72\linewidth,trim=0 10bp 0 10bp,clip]{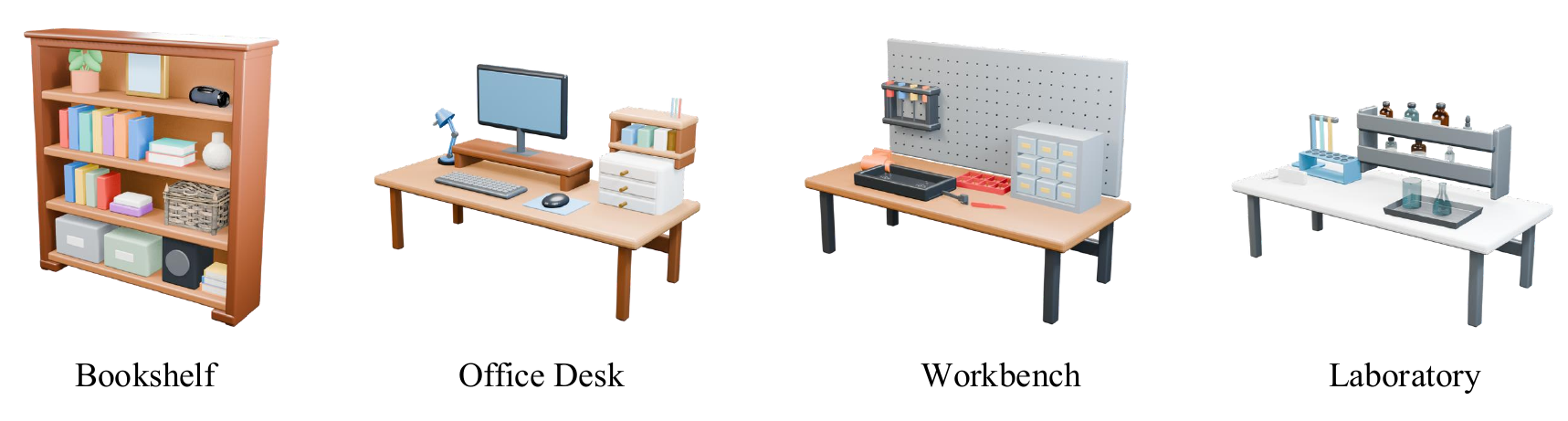}
    \vspace{-4pt}
    \caption{\textbf{Multiple support surfaces.} Bookshelf, office, workbench, and laboratory.}
    \label{fig:multi_support}
\end{figure}

Figure~\ref{fig:multi_support} shows how the same placement instructions handle
nested supports (e.g., a desk supporting a riser that supports a monitor),
assigning objects to surfaces or compartments and aligning transformed lower
bounds to support heights; separate stability and execution tests follow
Appendix~\ref{app:embodied100}.

\providecolor{rrReal}{HTML}{E07B39}\providecolor{rrTacer}{HTML}{1D6FB8}
\subsection{Real-Robot Evaluation}
\label{app:real_robot}

\begin{figure}[htbp]
\centering
\begin{tikzpicture}[inner sep=0pt]
  \def\ph{1.95in}
  \def\wa{2.600in}
  \def\wb{1.194in}
  \def\pgap{0.22in}
  \begin{scope}
    \clip[rounded corners=3pt] (0,0) rectangle (\wa,\ph);
    \node[anchor=south west] at (0,0) {\includegraphics[width=\wa,height=\ph]{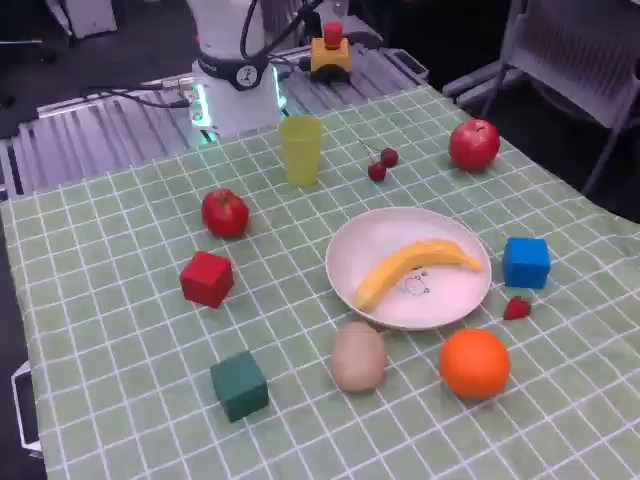}};
  \end{scope}
  \node[anchor=north,font=\small] at (0.5*\wa,-4pt) {(a) Workspace seen by the fixed camera};
  \begin{scope}[xshift=\wa+\pgap]
    \clip[rounded corners=3pt] (0,0) rectangle (\wb,\ph);
    \node[anchor=south west] at (0,0) {\includegraphics[width=\wb,height=\ph]{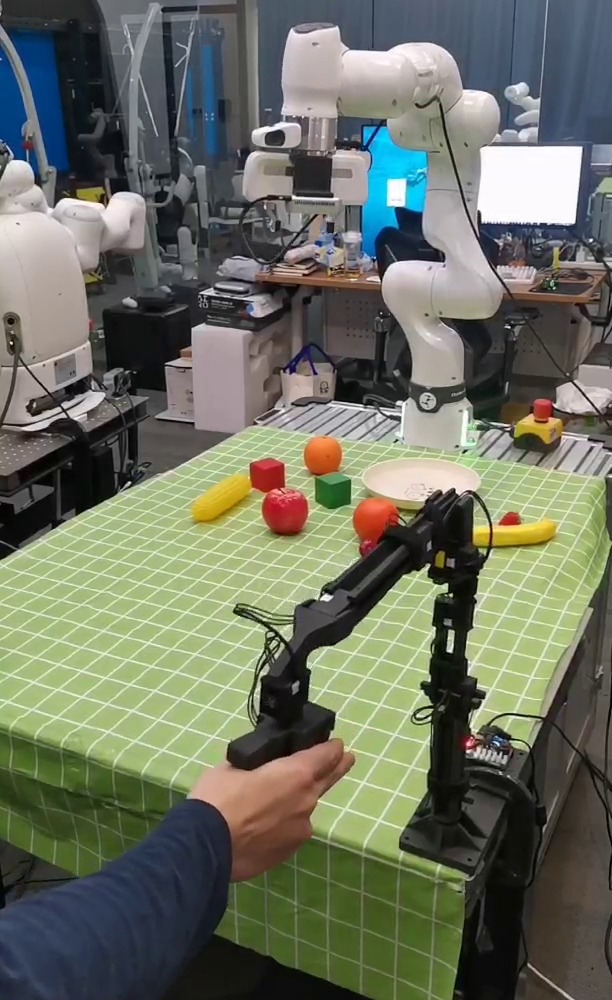}};
  \end{scope}
  \node[anchor=north,font=\small] at (\wa+\pgap+0.5*\wb,-4pt) {(b) GELLO teleoperation};
\end{tikzpicture}
\caption{\textbf{Real-robot platform.} (a) Workspace view from the calibrated fixed camera. (b) The operator moves the GELLO leader arm (front) while the Franka FR3 follows it (back).}
\label{fig:rr_platform}
\end{figure}

\textbf{Platform.} A Franka FR3 is teleoperated with a GELLO leader--follower system on ROS~2 Humble (Figure~\ref{fig:rr_platform}). We record fixed- and wrist-camera RGB, measured joint angles, gripper width, and operator commands at 25\,Hz. At test time, the robot controller executes the action sequences predicted by the policy.

\begin{figure}[htbp]
\centering
\begin{minipage}[c]{0.77\linewidth}\centering\scriptsize
\setlength{\tabcolsep}{1pt}
\begin{tabular}{@{}r@{\hspace{3pt}}ccc@{}}
 & (a) Real photograph & (b) TACER twin, matched view & (c) TACER twin, robot camera \\
\rotatebox{90}{\parbox{1.0in}{\centering Banana pick}} &
\includegraphics[width=1.33in]{fig/real_robot/banana_real.jpg} & \includegraphics[width=1.33in]{fig/real_robot/banana_twin_photo.jpg} & \includegraphics[width=1.33in]{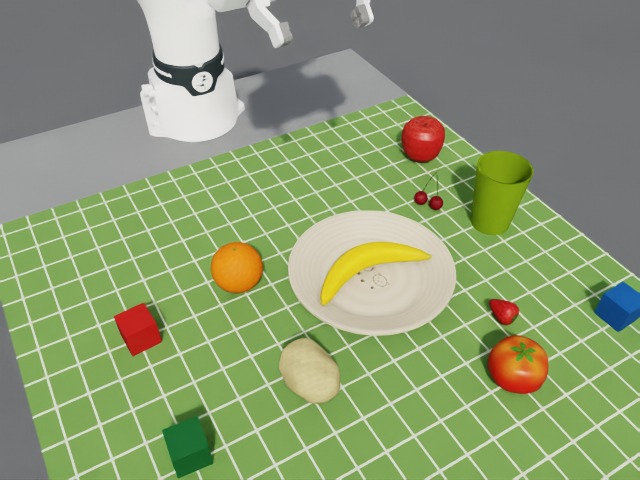} \\
\rotatebox{90}{\parbox{1.0in}{\centering Apple-to-plate}} &
\includegraphics[width=1.33in]{fig/real_robot/apple_real.jpg} & \includegraphics[width=1.33in]{fig/real_robot/apple_twin_photo.jpg} & \includegraphics[width=1.33in]{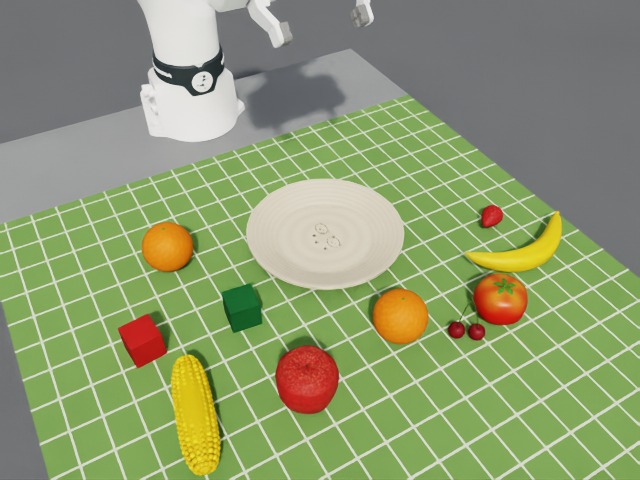} \\
\end{tabular}
\end{minipage}\hfill
\begin{minipage}[c]{0.2\linewidth}\centering
\begin{tikzpicture}[font=\scriptsize,scale=0.33]
\draw[-{Stealth[length=3pt]},gray] (-3.1,0)--(3.1,0) node[right]{$x$};
\draw[-{Stealth[length=3pt]},gray] (0,-3.1)--(0,3.1) node[above]{$y$};
\draw[rrReal,thick,dashed] (-2.5,-2.5) rectangle (2.5,2.5);
\fill[rrTacer!20] (-1,-1) rectangle (1,1); \draw[rrTacer,thick] (-1,-1) rectangle (1,1);
\node[rrTacer,font=\tiny,anchor=south,fill=white,inner sep=0.8pt] at (1.1,1.15) {$\pm1$\,cm};
\node[rrReal,font=\tiny,anchor=north west,fill=white,inner sep=0.8pt] at (0.15,-2.65) {$\pm2.5$\,cm};
\node[anchor=north] at (0,-3.85) {object position};
\begin{scope}[shift={(0,-9.6)}]
\draw[rrReal,thick,dashed] (0,0)--(60:3) arc (60:120:3)--cycle;
\fill[rrTacer!20] (0,0)--(80:3) arc (80:100:3)--cycle;
\draw[rrTacer,thick] (0,0)--(80:3) arc (80:100:3)--cycle;
\node[rrTacer,font=\tiny,anchor=south] at (90:3.1) {$\pm10^\circ$};
\node[rrReal,font=\tiny,anchor=east] at (120:3.1) {$\pm30^\circ$};
\node[anchor=north] at (0,-0.25) {target yaw};
\end{scope}
\end{tikzpicture}
\end{minipage}
\caption{\textbf{Real workspaces and TACER twins.} (a) Photograph of the real workspace given to TACER. (b) The generated twin rendered from an estimated matching viewpoint; for display, the tablecloth is extended to the image border and the arm keeps its default pose. (c) The same twin from the calibrated fixed camera used for simulated data collection. Right: object perturbations used for simulation data (solid, blue) and the maximum deviations of the real test layouts (dashed, orange).}
\label{fig:rr_twin}
\end{figure}

\textbf{Cameras and trajectory splits.} The simulated fixed camera uses the real calibration relative to the robot base; the wrist camera uses the calibration relative to \texttt{fr3\_hand}. Figure~\ref{fig:rr_twin} compares the camera views and the ranges of training and test layouts. A few held-out layouts also vary lighting or distractors. Table~\ref{tab:rr_data} lists the trajectory pools; normalization statistics use training data only.

\begin{table}[htbp]
\centering\small
\caption{\textbf{Real-robot data splits.} Trajectory counts; splits are made by whole trajectory.}
\label{tab:rr_data}
\begin{tabular}{lcccc}
\toprule
 & \multicolumn{2}{c}{Banana pick} & \multicolumn{2}{c}{Apple-to-plate} \\
\cmidrule(lr){2-3}\cmidrule(lr){4-5}
Source & Train & Held-out & Train & Held-out \\
\midrule
Real teleoperation (25\,Hz) & 24 & 6 & 43 & 7 \\
TACER simulation (30\,Hz) & 105 & 20 & 105 & 20 \\
\bottomrule
\end{tabular}
\end{table}

\textbf{Training.} We fine-tune all $\pi_{0.5}$ parameters for 2,000 steps on banana pick and 2,500 on apple-to-plate, with a 16-step action horizon. The state comprises seven joint angles in radians and the normalized gripper opening. We convert absolute joint targets to offsets from the measured angles for training and back to absolute targets for execution. Real gripper commands are binary (0 open, 1 closed). Simulation-only training uses continuous closure ratios and 60 banana or 100 apple trajectories from the respective training pools. For co-training, we binarize gripper actions in both domains and resample the simulated data from 30 to 25\,Hz. Each batch contains 16 real and 16 simulated samples; the two domains contribute equally to normalization.

\begin{figure}[htbp]
\centering\scriptsize
\setlength{\tabcolsep}{1.5pt}
\makebox[\textwidth][c]{%
\begin{tabular}{@{}r@{\hspace{3pt}}ccccc@{}}
 & Start & Approach & Grasp & Lift / transport & Hold / place \\
\rotatebox{90}{\parbox{0.85in}{\centering Banana\\TACER twin}} & \includegraphics[width=1.14in]{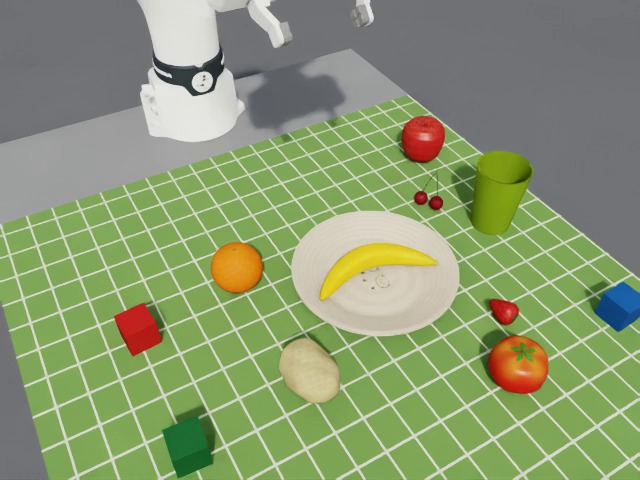} & \includegraphics[width=1.14in]{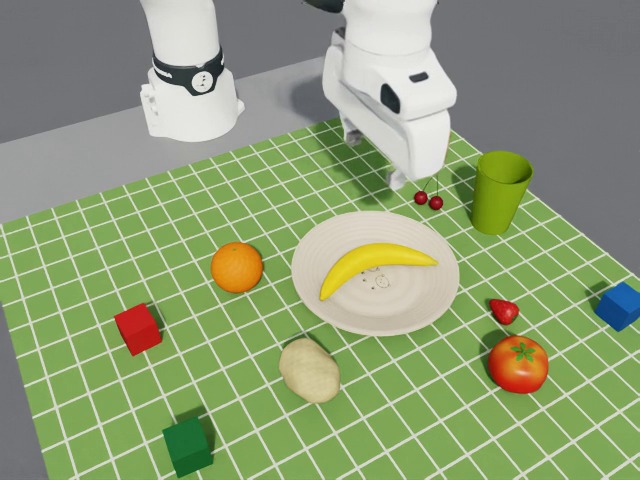} & \includegraphics[width=1.14in]{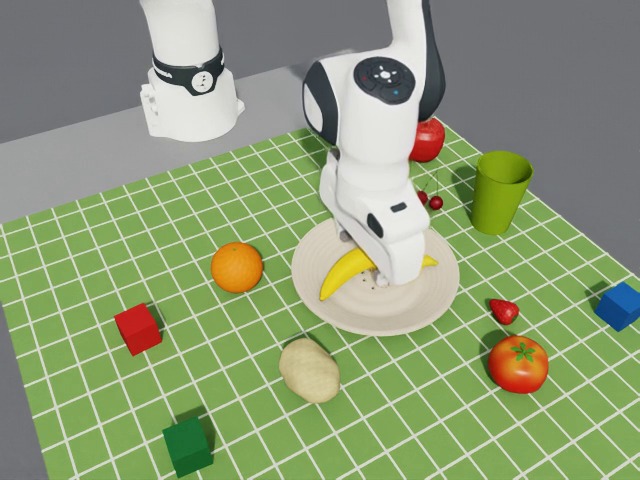} & \includegraphics[width=1.14in]{fig/real_robot/banana_sim_3.jpg} & \includegraphics[width=1.14in]{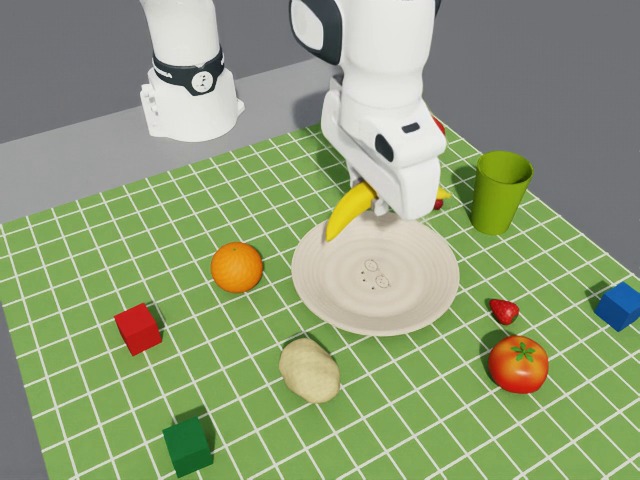} \\
\rotatebox{90}{\parbox{0.85in}{\centering Banana\\real robot}} & \includegraphics[width=1.14in]{fig/real_robot/banana_real_0.jpg} & \includegraphics[width=1.14in]{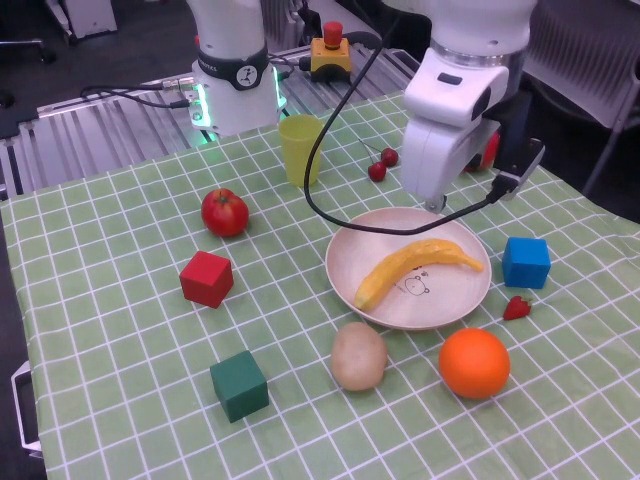} & \includegraphics[width=1.14in]{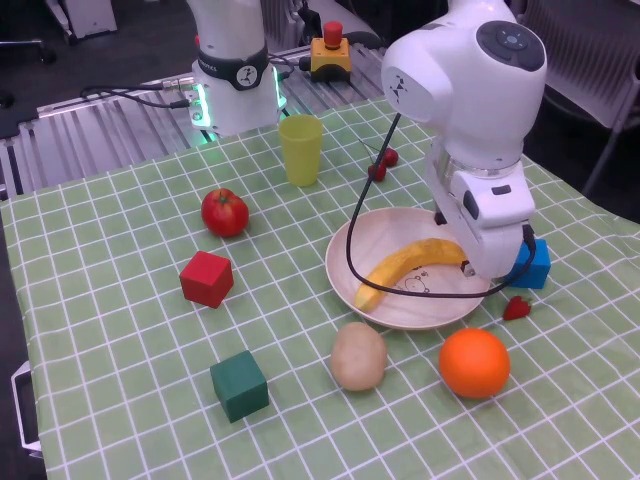} & \includegraphics[width=1.14in]{fig/real_robot/banana_real_3.jpg} & \includegraphics[width=1.14in]{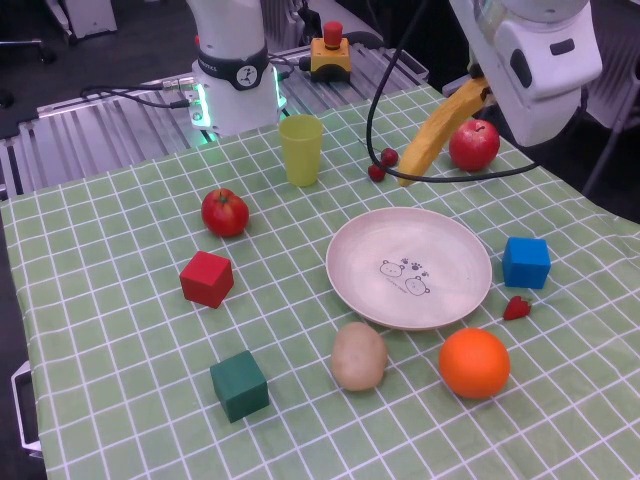} \\[3pt]
\rotatebox{90}{\parbox{0.85in}{\centering Apple\\TACER twin}} & \includegraphics[width=1.14in]{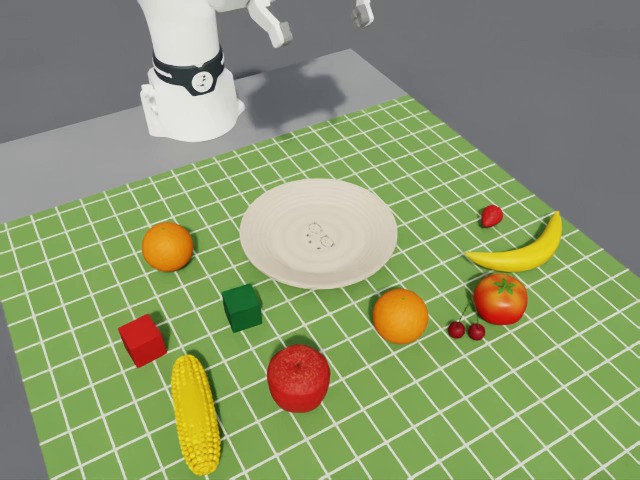} & \includegraphics[width=1.14in]{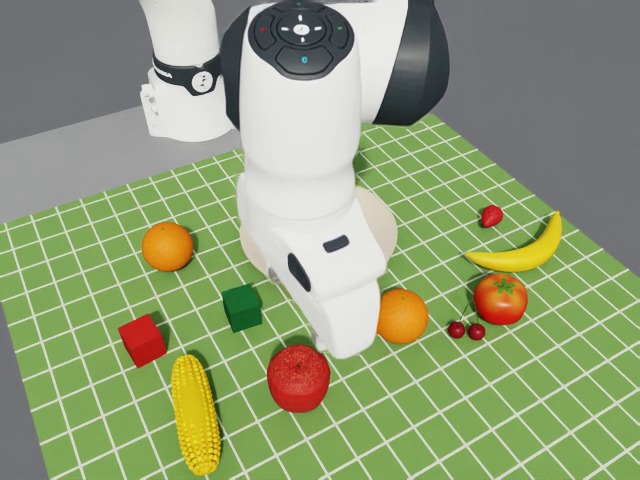} & \includegraphics[width=1.14in]{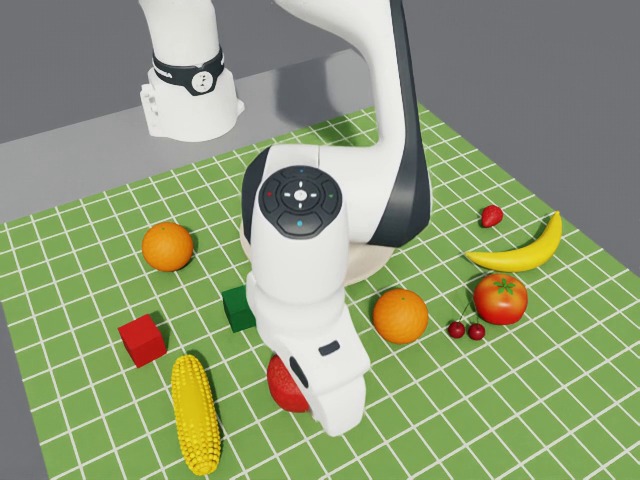} & \includegraphics[width=1.14in]{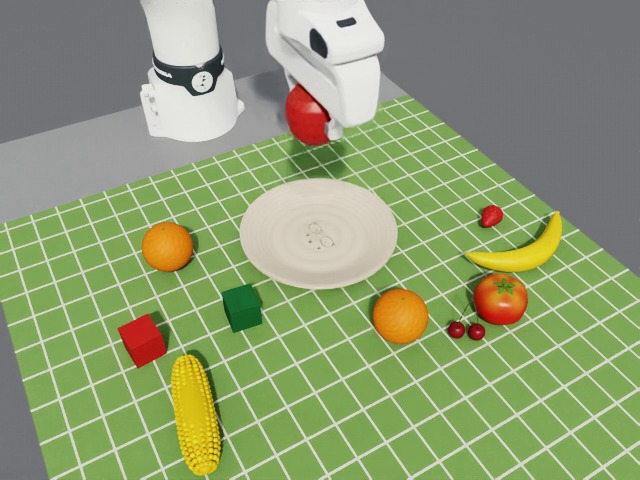} & \includegraphics[width=1.14in]{fig/real_robot/apple_sim_4.jpg} \\
\rotatebox{90}{\parbox{0.85in}{\centering Apple\\real robot}} & \includegraphics[width=1.14in]{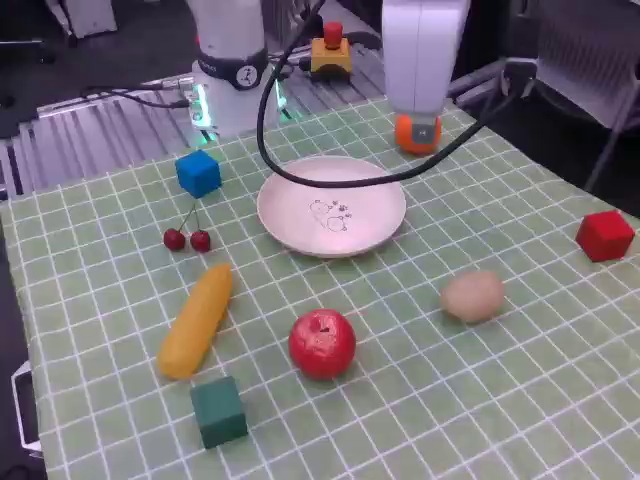} & \includegraphics[width=1.14in]{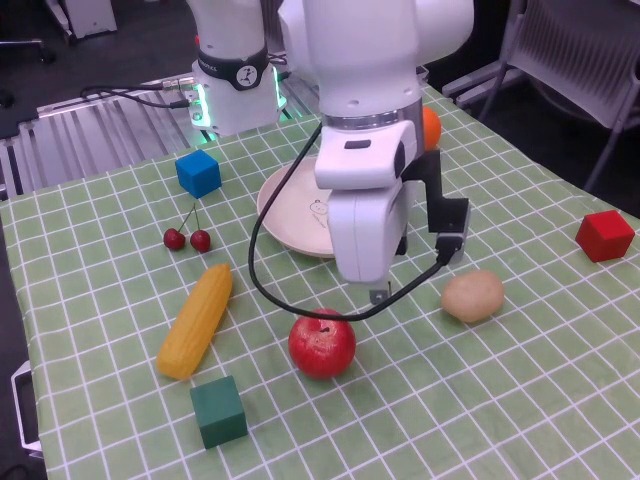} & \includegraphics[width=1.14in]{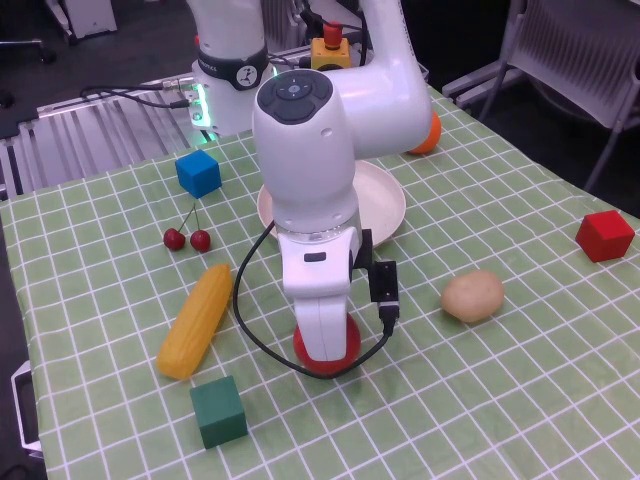} & \includegraphics[width=1.14in]{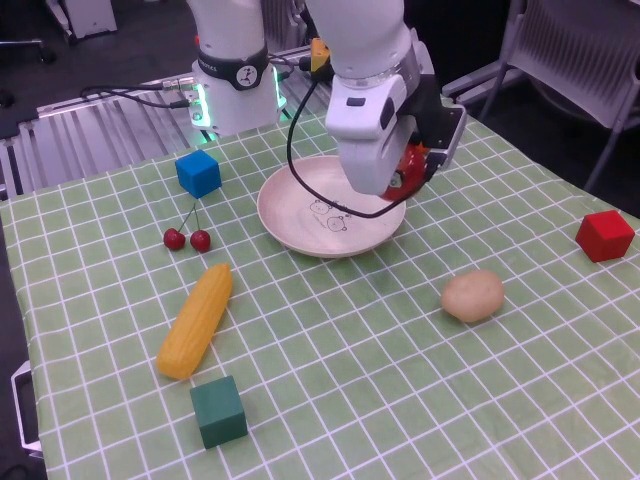} & \includegraphics[width=1.14in]{fig/real_robot/apple_real_4.jpg} \\
\end{tabular}%
}
\caption{\textbf{Simulated demonstrations and real-robot rollouts.} For each task, the upper row shows a demonstration collected in the TACER twin and the lower row a real rollout of the co-trained policy, both from the calibrated fixed camera. Real rollouts use test layouts that differ from the simulated one. Full videos are available on the project page.}
\label{fig:rr_rollouts}
\end{figure}

Section~\ref{sec:exp_real_robot} gives the test conditions and success criteria. Figure~\ref{fig:rr_rollouts} shows corresponding stages of a simulated demonstration and a real rollout for each task.

\section{Additional Baselines and Qualitative Results}
\label{app:additional_results}
\label{app:qualitative}

\subsection{Comparison with SceneSmith and GPT-6 Astra}
\label{app:new_baselines}
\paragraph{Setup.} We evaluate two additional baselines on 50 cases drawn from Embodied-100 (20 rigid and 30 articulated tasks), allocated across the nine domains in proportion and stratified by object count within each domain. \textbf{SceneSmith-Table}~\citep{scenesmith2026} uses a native resumable checkpoint with a neutral room shell and an empty $1.2\times0.7$\,m table at 0.75\,m height. We run only its official small-object stage, keeping its native GPT-5.2 planner, designer, and critic, gpt-image-1.5, asset routing, SAM3D-based asset generation, retrieval, and Drake physics; stacked and contained objects are evaluated against their actual supporting object. For \textbf{GPT-6 Astra}, each case is an independent gpt-6-astra (high) session that starts from an equally sized empty table, writes Blender/Python code to model and place objects, may repeatedly render and check contacts and displacement in MuJoCo, and submits an editable scene. It uses no external image or 3D generation, with at most 32 tool actions and 3,600\,s per case. Costs are model costs per case.

\begin{table}[!htbp]
\centering\footnotesize
\setlength{\tabcolsep}{4pt}
\vspace{-4pt}
\caption{\textbf{Text-track results on the 50-case subset} (pass rate, \%) and model cost per case.}
\label{tab:newbase_text}
\begin{tabular}{lccccccccc}
\toprule
Method & CNT & REL & PLC & ATR & COL & SUP & EDGE & CLR & Cost (USD) \\
\midrule
TabletopGen & 67.08 & 24.00 & 25.00 & 56.65 & 68.00 & 98.57 & 96.72 & 62.00 & \textbf{0.67} \\
SceneSmith & 67.08 & 74.50 & 47.50 & 62.43 & 78.00 & 81.50 & 98.69 & 36.00 & 3.41 \\
GPT-6 Astra & 93.46 & \textbf{84.50} & 92.92 & 67.05 & 98.00 & \textbf{99.22} & \textbf{100.00} & 76.00 & 3.22 \\
TACER & \textbf{99.59} & 81.50 & \textbf{96.46} & \textbf{67.63} & \textbf{100.00} & 98.64 & \textbf{100.00} & \textbf{78.00} & 1.29 \\
\bottomrule
\end{tabular}
\vspace{-8pt}
\end{table}

\begin{table}[!htbp]
\centering\footnotesize
\setlength{\tabcolsep}{4pt}
\vspace{-6pt}
\caption{\textbf{Image-track results on the 50-case subset.} Pass rates (\%) and appearance similarity.}
\label{tab:newbase_image}
\begin{tabular}{lccccccccc}
\toprule
Method & CNT & REL & PLC & ATR & COL & SUP & LPIPS $\downarrow$ & DINO $\uparrow$ & CLIP $\uparrow$ \\
\midrule
GPT-6 Astra & 68.71 & 50.79 & 49.89 & 72.19 & 88.00 & 96.12 & 0.2872 & \textbf{0.8556} & 0.9044 \\
TACER & \textbf{99.59} & \textbf{85.34} & \textbf{97.83} & \textbf{84.49} & \textbf{98.00} & \textbf{99.40} & \textbf{0.2503} & 0.8474 & \textbf{0.9269} \\
\bottomrule
\end{tabular}
\vspace{-8pt}
\end{table}

\begin{table}[!htbp]
\centering\footnotesize
\vspace{-6pt}
\caption{\textbf{Task success on Embodied-100.} Articulated tasks use TabletopGen + Articraft; N/S: no articulated assets.}
\label{tab:newbase_embodied}
\begin{tabular}{lcc}
\toprule
Method & RigidManip-60 & Articulation-40 \\
\midrule
TabletopGen (+ Articraft) & 12/60 (20.0\%) & 2/40 (5.0\%) \\
GPT-6 Astra & 18/60 (30.0\%) & N/S \\
TACER & \textbf{43/60 (71.7\%)} & \textbf{24/40 (60.0\%)} \\
\bottomrule
\end{tabular}
\vspace{-8pt}
\end{table}

\paragraph{Results.} GPT-6 Astra produces realistic scenes, leading text-track REL and image-track DINOv2 similarity (Tables~\ref{tab:newbase_text} and~\ref{tab:newbase_image}). Yet its scenes are much less usable for interaction: on RigidManip-60 (Table~\ref{tab:newbase_embodied}), Astra reaches 60.0\% target stability and 18/60 (30.0\%) task success, versus 93.3\% and 43/60 (71.7\%) for TACER, and it produces no articulated assets. Realistic appearance and plausible layout alone therefore do not yield simulation-ready, interactable scenes. TACER also costs less than half as much per case as SceneSmith and Astra; TabletopGen is cheaper but far less faithful to the input.

\subsection{Text- and Image-Conditioned Comparisons}
\label{app:text_comparisons}

\begin{figure}[!htbp]
    \centering
    \vspace{-4pt}
    \includegraphics[width=0.94\linewidth]{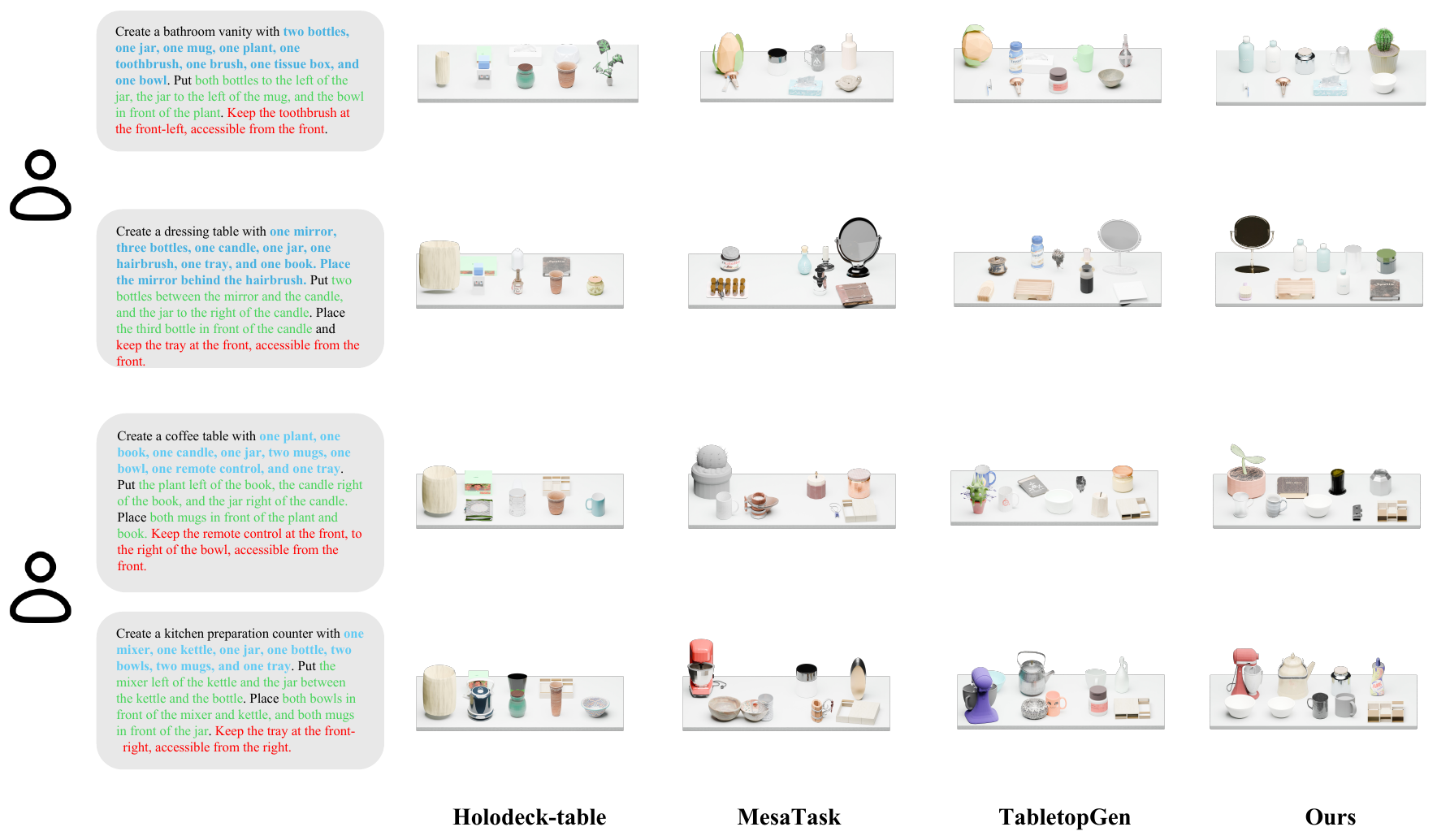}
    \vspace{-6pt}
    \caption{\textbf{Additional text-conditioned comparisons.} Scene specifications and generated layouts; colored text highlights inventories, relations, and clearance.}
    \label{fig:text_comparison_previous}
\end{figure}

\begin{figure}[!p]
    \centering
    \makebox[\textwidth][c]{\includegraphics[width=6.45in,trim=12bp 50bp 55bp 18bp,clip]{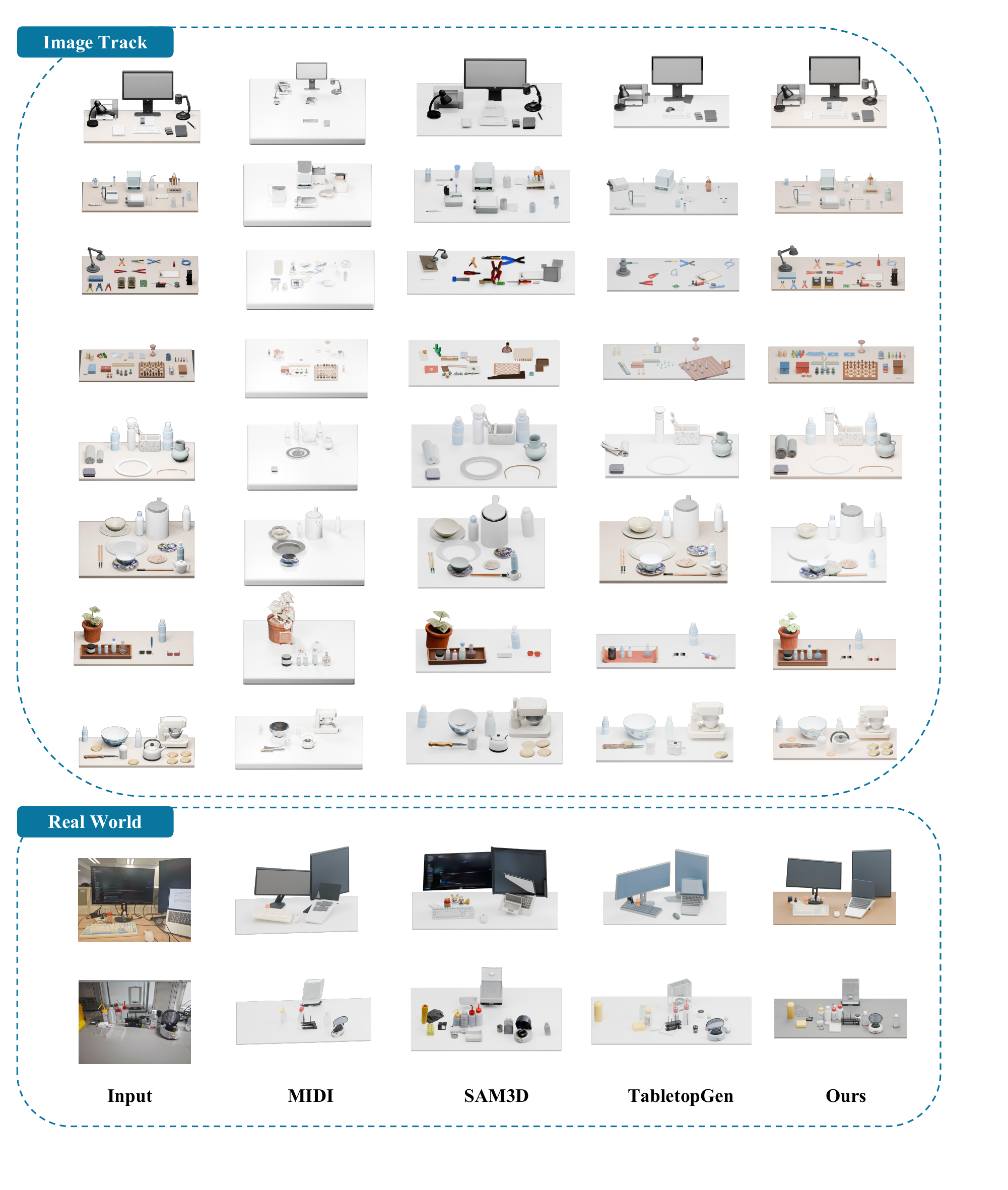}}
    \caption{\textbf{Additional image-conditioned comparisons.}
    Top: synthetic Image-track comparisons across office, laboratory, workbench,
    gaming, bathroom, dining, dressing, and kitchen settings.
    Bottom: reconstructions from real office and laboratory photographs.
    Columns show the input, MIDI, SAM3D, TabletopGen, and TACER (Ours).}
    \label{fig:image_comparison_previous}
\end{figure}

Figure~\ref{fig:text_comparison_previous} pairs text specifications with
generated layouts; Figure~\ref{fig:image_comparison_previous} shows additional
image-conditioned comparisons across eight synthetic domains and two real
photographs.

\clearpage
\subsection{Qualitative Interaction Sequences}
\label{app:interaction_sequences}

\begin{figure}[!htbp]
    \centering
    \makebox[\textwidth][c]{\includegraphics[width=6.45in]{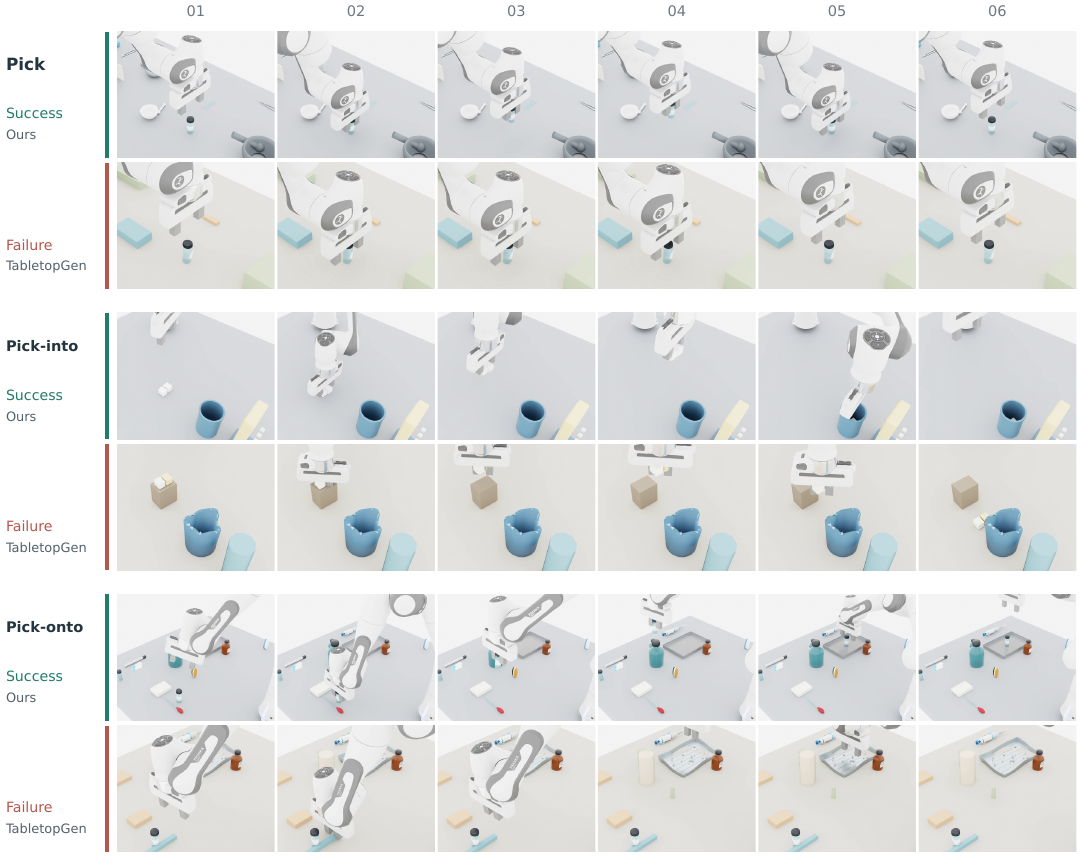}}
    \caption{\textbf{Rigid-object execution.}
    Pick, Pick-into, and Pick-onto: TACER successes (top) and baseline failures
    (bottom) per task. Frames progress from left to right.}
    \label{fig:interaction_sequences}
\end{figure}

\begin{figure}[!t]
    \centering
    \makebox[\textwidth][c]{\includegraphics[width=6.15in]{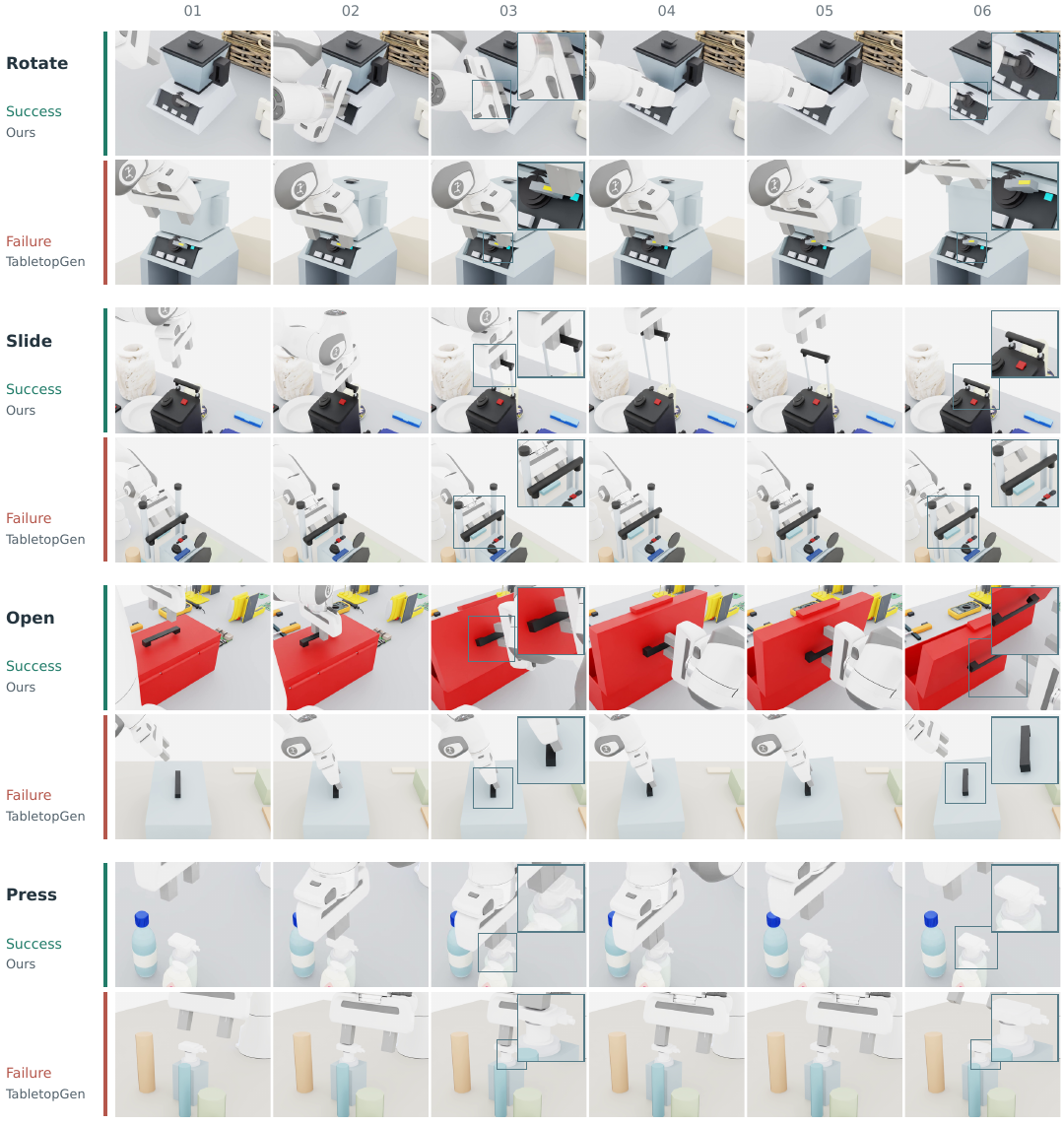}}
    \vspace{-4pt}
    \caption{\textbf{Articulated execution.}
    Rotate, Slide, Open, and Press: TACER successes (top) and baseline failures
    (bottom) per task. Frames progress from left to right;
    insets highlight the interacting parts.}
    \label{fig:articulated_interaction_sequences}
\end{figure}

Figures~\ref{fig:interaction_sequences}
and~\ref{fig:articulated_interaction_sequences} contrast TACER
successes with baseline failures in rigid and articulated tasks.

\clearpage

\section{Limitations and Scope}
\label{app:limitations}
TACER builds scenes on tabletop supports, including nested shelves and racks
(Appendix~\ref{app:multi_support}). Extending the method to a room would require
placing furniture and checking navigation paths and robot reach across workspaces.
The current asset and simulation checks cover rigid and articulated objects;
deformable objects and fluids require models of how materials change over time.
Our physical evaluation covers two manipulation tasks on a Franka FR3, with
ten layouts per task and training condition (Section~\ref{sec:exp_real_robot}).

\end{document}